\documentclass[10pt,twocolumn,letterpaper]{article}

\usepackage[pagenumbers]{cvpr} %
\usepackage{float}
\usepackage{multirow}
\usepackage{booktabs}
\usepackage[normalem]{ulem}

\usepackage{amsmath}
\usepackage{booktabs}
\usepackage{multirow}

\newcommand{\TODO}[1]{\textbf{\color{red}[TODO: #1]}}

\newcommand{\MM}[1]{\textbf{\color{blue}\textbf{[MM: #1]}}}

\newcommand{\methodname}{OGFlow}

\apptocmd{\normalsize}{%
  \setlength{\abovedisplayskip}{5pt plus 1pt minus 2pt}%
  \setlength{\belowdisplayskip}{5pt plus 1pt minus 2pt}%
  \setlength{\abovedisplayshortskip}{2pt plus 1pt}%
  \setlength{\belowdisplayshortskip}{3pt plus 1pt minus 1pt}%
}{}{}
\normalsize

\definecolor{cvprblue}{rgb}{0.21,0.49,0.74}

\usepackage[pagebackref,breaklinks,colorlinks,allcolors=cvprblue]{hyperref}

\def\paperID{24989} %
\def\confName{CVPR}
\def\confYear{2027}

\title{OGFlow: Observation-Guided Flow Matching for Fine-Grained \\ Geometric Facial Editing} 

\author{
Mayur Deshmukh \quad
Shreyas Sachan \quad
Sidharth Nair \\[0.6em]
Shafee Hassan \quad
Noshaba Cheema \quad
Mohit Mendiratta \\[1em]
Qoves Inc.
\url{}
}

\begin{document}
\newcommand{\mainresultstable}{%
\begin{table*}[t]
\centering
\caption{\textbf{Quantitative comparison.} We compare our method to existing methods in terms of edit accuracy, identity preservation, and detail fidelity, and highlight the best result in \textbf{bold}. Our method achieves the best result on ten of the twelve metrics and remains close to the best on the other two.}
\label{tab:main_results}
\setlength{\tabcolsep}{4pt}
\renewcommand{\arraystretch}{0.9}
\resizebox{\textwidth}{!}{%
\begin{tabular}{lll cccccc cc cccc}
\toprule
\multirow{2}{*}{Method} & \multirow{2}{*}{Cond.} & \multirow{2}{*}{Backbone} & \multicolumn{6}{c}{Edit Accuracy} & \multicolumn{4}{c}{Identity Preservation} & \multicolumn{2}{c}{Detail Fidelity} \\
\cmidrule(lr){4-9} \cmidrule(lr){10-13} \cmidrule(lr){14-15}
 & & & DR$\to$1 & CE\,(px) $\downarrow$ & CA@1px (\%) $\uparrow$ & MD\,(px) $\downarrow$ & WE $\downarrow$ & Flow rec.$\to$1 & LPIPS$_{\text{out}}$ $\downarrow$ & Shift (px) $\downarrow$ & ArcFace$_{\text{out}}$ $\uparrow$ & ArcFace$_{\text{edit}}$ $\uparrow$ & LPIPS$_{\text{edit}}$ $\downarrow$ & Detail $\uparrow$ \\
\midrule
\multicolumn{15}{l}{\textbf{\textit{Instruction-based editing}}} \\
FLUX.1 Kontext~\cite{labs2025flux} & Text & - & 0.22 & 3.42 & 28.8 & 6.33 & 11.75 & 0.30 & 0.0356 & 1.88 & 0.965 & 0.971 & 0.1023 & 0.62 \\
Qwen-Image-Edit~\cite{wu2025qwen} & Text & -  &  0.44 & 3.84 & 15.7 & 6.25 & 16.77 &  1.76 & 0.0273 & 0.40 & 0.949 & 0.909 & 0.1732 & 0.42  \\
\midrule
\multicolumn{15}{l}{\textbf{\textit{Drag-based editing}}} \\
DragDiffusion~\cite{shi2024dragdiffusion} & Points & SD1.5 & 0.57 & 1.51 & 43.8 & \textbf{3.38} & 6.98 & 0.59 & 0.0017 &  0.04 & 0.999 & 0.974 & 0.0608 &  0.63 \\
FastDrag~\cite{zhao2024fastdrag} & Points & SD1.5 & 0.41 & 1.79 & 39.1 & 3.59 & 7.33 & 0.61 &  0.0023 &  0.05 & 0.998 & 0.977 & 0.0840 & 0.61 \\
DragFlow~\cite{zhou2026dragflow} & Region & FLUX.1 & 0.39 & 1.82 & 46.0 & 3.97 & 7.53 &  1.23 &   \textbf{0.0005} &  0.02 &   0.999 &  0.981 &  0.0590 &  0.70  \\
\midrule
\multicolumn{15}{l}{\textbf{\textit{Field-guided editing}}} \\
Motion Guidance~\cite{geng2024motion} & Field & SD1.4 & 0.45 & 4.26 & 15.8 & 6.69 & 17.50 & 1.19 & 0.1134 & 2.47 & 0.897 & 0.856 & 0.2587 & 0.26 \\
FreeFine~\cite{zhu2025training} & Field & SD & 0.65 & 1.18 & 53.6 & 3.48 & 5.75 & 1.03 &  0.0024 &  0.05 &   0.999 &  0.969 & 0.0546 &  0.69 \\
\midrule
\multicolumn{15}{l}{\textbf{\textit{Warp + generative refinement}}} \\
Warp + SDEdit~\cite{meng2022sdedit} & Warp & FLUX.1 & 0.57 & 1.43 & 53.1 & 3.92 & 8.14 & 0.78 &  0.0048 &  0.13 & 0.996 & 0.936 & 0.1176 & 0.56 \\
Warp + Differential Diffusion~\cite{levin2025differential} & Warp & FLUX.1 & 0.61 & 1.36 & 52.9 & 3.80 & 7.42 & 0.79 &  0.0041 &  0.13 &   0.998 & 0.940 & 0.1004 & 0.58 \\
Inpaint4Drag~\cite{lu2025inpaint4drag} & Warp & FLUX.1 & 0.60 & 1.38 & 57.1 & 3.79 & 3.61 & 0.87 & 0.0021 &  0.03 & 0.999 & 0.975 & 0.0521 & 0.81 \\
Magic Fixup~\cite{alzayer2025magic} & Warp & SD1.4 & 0.38 & 1.71 & 48.7 & 3.80 & 6.21 & 0.59 &  0.0015 &  0.03 &   0.999 &  0.978 & 0.0560 & 0.68 \\
\midrule
\multicolumn{15}{l}{\textbf{\textit{Inverse-problem solvers}}} \\
FlowChef~\cite{patel2025flowchef} & Field &  SD3 &  0.60 & 1.05 & 66.5 & 5.01 & 4.58 & 0.91 &  0.0067 &  0.03 &   0.999 &   0.969 & 0.1141 &  0.74 \\
FlowDPS~\cite{kim2025flowdps} & Field &  SD3 & 0.60 & 1.08 & 67.2 & 3.91 & 3.76 & 0.99 &  0.0043 &  0.03 &  0.999 &  0.973 & 0.0842 & 0.65 \\
\midrule
\multicolumn{15}{l}{\textbf{\textit{Reference}}} \\
No edit (input) & -- & -- & 0.00 & 2.66 & 35.0 & 4.11 & 7.28 & 0.00 & 0.0000 & 0.00 & 1.000 & 1.000 & 0.0000 & 1.00 \\
Simple Warp \cite{bookstein1989principal} & -- & -- & 0.96 & 0.51 & 81.0 & 3.51 & 3.64 & 3.36 & 0.0023 & 0.21 & 0.999 & 0.970 & 0.0294 & 0.84 \\

\midrule
\textbf{Ours} & Field & FLUX.1 & \textbf{0.87} & \textbf{0.40} & \textbf{85.3} & 3.50 & \textbf{0.79} & \textbf{1.00} & {0.0006} & \textbf{0.01} & \textbf{1.000} & \textbf{0.988} & \textbf{0.0184} & \textbf{0.97} \\
\bottomrule
\end{tabular}%
}
\end{table*}%
}

\newcommand{\mainablations}{%
\begin{table}[t]
\centering
\caption{\textbf{Ablation study.} Ablate on the London Face Dataset only}
\label{tab:main_ablations}
\setlength{\tabcolsep}{3pt}
\resizebox{\linewidth}{!}{%
\begin{tabular}{l cc cc}
\toprule
& \multicolumn{2}{c}{Edit accuracy} &\multicolumn{2}{c}{Detail fidelity} \\
\cmidrule(lr){2-3} \cmidrule(lr){4-5}
Variant (w/o each module)& CE (px)\ $\downarrow$ & CA@1px \,(\%) $\uparrow$  & LPIPS$_\text{edit}$ $\downarrow$ & Detail $\uparrow$ \\
\midrule
Layered scene (\cref{subsec:geometry_layers})  & 0.594 & 71.2  & 0.0031 & 0.9612 \\
Measurement model (\cref{subsec:measurementmodel})                 & 1.546 & 53.7 & 0.0537 & 0.9313 \\
Spectral admission (\cref{subsec:spectral_admission})           & 0.567 & 70.4 & 0.0039 & 0.9681 \\
Measurement-guided sampling  (\cref{subsec:diffusion_sampling}) & 0.567 & 70.5 & 0.0038 & 0.9659 \\
Final composition + measurement fit (\cref{subsec:final_reconstruction}) & 0.643 & 68.0 & 0.0330 & 0.8767\\
\midrule
\textbf{Full method} & \textbf{0.558} & \textbf{72.9} & \textbf{0.0030} & \textbf{0.9774} \\
\bottomrule
\end{tabular}}
\end{table}
}

\newcommand{\peredittable}{%
\begin{table*}[t]
\centering
\caption{Contour progress per edit type (1: the edited contour lands on the target, 0: unchanged; SAM3 instrument, colour-profile instrument for lip fullness, whose lip line is not a segmentation boundary). Medians over 10 subjects. The exact warp is the instrument ceiling: nose-tip edits prescribe sub-pixel motion, so even the exact warp reaches only 0.45. Ranked by closeness to 1 (overshoot counts as error); best in \textbf{bold}, second \underline{underlined} (exact warp not ranked). Values for methods that shift the whole frame (FLUX.1 Kontext, GPT Image 2; Tab.~\ref{tab:main_results}, \emph{Shift}) include that global motion. $^\dagger$Missing cases shown as --.}
\label{tab:per_edit}
\setlength{\tabcolsep}{3pt}
\resizebox{\textwidth}{!}{%
\begin{tabular}{l cccccccccccc}
\toprule
Method & Cheek red. & Chin down. & Chin narr. & Chin adv. & Chin red. & Chin width & Dorsal aug. & Forehead & Jaw wid. & Lip full. & Neck thick. & Nose tip \\
\midrule
FLUX.1 Kontext~\cite{labs2025flux} & 0.01 & $-$2.85 & $-$0.49 & $-$1.04 & 0.05 & 0.64 & 0.02 & 1.33 & $-$0.53 & $-$0.26 & $-$0.69 & $-$0.01 \\
GPT Image 2~\cite{openai2026gptimage} & \underline{0.69} & $-$0.98 & \underline{0.31} & $-$0.21 & 0.49 & $-$0.02 & \textbf{0.94} & 1.18 & 0.03 & 0.21 & \textbf{1.07} & $-$0.83 \\
Nano Banana Pro~\cite{google2025nanobanana} & 0.09 & 0.60 & 0.10 & \textbf{1.18} & 0.40 & 0.61 & 0.73 & \underline{0.88} & 0.52 & \underline{0.55} & \underline{1.08} & \textbf{0.84} \\
DragFlow~\cite{zhou2026dragflow} & 0.04 & 0.78 & 0.07 & 0.78 & 0.87 & $-$0.02 & 0.84 & 0.16 & 0.08 & 0.05 & $-$0.02 & $-$0.05 \\
Motion Guidance~\cite{geng2024motion}$^\dagger$ & 0.34 & $-$0.26 & $-$0.97 & -- & -- & 0.66 & $-$0.17 & 0.42 & $-$0.63 & 0.12 & $-$0.46 & $-$0.42 \\
FreeFine~\cite{zhu2025training} & 0.59 & \underline{0.83} & $-$0.08 & 0.80 & \underline{1.11} & \underline{0.79} & 0.80 & 0.83 & \underline{0.76} & \textbf{0.92} & 0.80 & 0.14 \\
\midrule
\textbf{Ours} & \textbf{1.05} & \textbf{1.05} & \textbf{0.95} & \underline{0.81} & \textbf{1.05} & \textbf{0.95} & \underline{0.90} & \textbf{0.94} & \textbf{0.85} & \textbf{0.92} & 0.82 & \underline{0.39} \\
\midrule
\textcolor{gray}{Exact warp} & \textcolor{gray}{1.04} & \textcolor{gray}{1.01} & \textcolor{gray}{0.81} & \textcolor{gray}{0.83} & \textcolor{gray}{1.05} & \textcolor{gray}{0.86} & \textcolor{gray}{0.89} & \textcolor{gray}{0.94} & \textcolor{gray}{0.84} & \textcolor{gray}{0.91} & \textcolor{gray}{0.85} & \textcolor{gray}{0.45} \\
\bottomrule
\end{tabular}%
}
\end{table*}%
}

\newcommand{\userstudytable}{%
\begin{table}[t]
\centering
\caption{\textbf{User study.} Percentage of A/B trials in which participants preferred our method over each baseline.}
\label{tab:user_study}
\small
\setlength{\tabcolsep}{4pt}
\resizebox{\ifdim\width>\linewidth\linewidth\else\width\fi}{!}{%
\begin{tabular}{l cc}
\toprule
Ours vs. & Edit accuracy (\%) $\uparrow$ & Realism (\%) $\uparrow$ \\
\midrule
DragDiffusion~\cite{shi2024dragdiffusion} & 82.4 & 74.6 \\
FreeFine~\cite{zhu2025training} & 72.5 & 69.8 \\
Inpaint4Drag~\cite{lu2025inpaint4drag} & 76.4 & 78.9 \\
FlowDPS~\cite{kim2025flowdps} & 83.0 & 87.1 \\
\midrule
Overall & \textbf{78.6} & \textbf{77.7} \\
\bottomrule
\end{tabular}}
\end{table}
}

\newcommand{\backboneablation}{%
\begin{table}[t]
\centering
\caption{\textbf{Generative backbone compatibility.}
Our framework achieves consistent edit accuracy and detail fidelity
across three pretrained generative backbones, demonstrating its
applicability beyond a specific generative model without additional
training.}
\label{tab:backbone_ablation}
\setlength{\tabcolsep}{3pt}
\resizebox{\linewidth}{!}{%
\begin{tabular}{l cc cc}
\toprule
& \multicolumn{2}{c}{Edit accuracy} &\multicolumn{2}{c}{Detail fidelity} \\
\cmidrule(lr){2-3} \cmidrule(lr){4-5}
Backbone & CE (px)\ $\downarrow$ & CA@1px \,(\%) $\uparrow$  & LPIPS$_\text{edit}$ $\downarrow$ & Detail $\uparrow$ \\
\midrule
Qwen-Image-Edit \cite{wu2025qwen} & 0.561 & 72.7 & 0.0028 & 0.9814 \\
Stable Diffusion 3 \cite{esser2024scaling} & 0.562 & 72.5 & \textbf{0.0026} & \textbf{0.9824} \\
\midrule
FLUX.1 Kontext \cite{labs2025flux} & \textbf{0.558} & \textbf{72.9} & 0.0030 & 0.9774 \\
\bottomrule
\end{tabular}}
\end{table}
}

\newcommand{\measurementablation}{%
\begin{table}[t]
\centering
\caption{\textbf{Visibility-aware measurement ablation} on London Face Dataset.}
\label{tab:measurement_ablation}
\setlength{\tabcolsep}{3pt}
\resizebox{\linewidth}{!}{%
\begin{tabular}{l cc cc}
\toprule
& \multicolumn{2}{c}{Edit accuracy} & \multicolumn{2}{c}{Detail fidelity} \\
\cmidrule(lr){2-3} \cmidrule(lr){4-5}
Measurement & CE (px)\ $\downarrow$ & CA@1px \,(\%) $\uparrow$ & LPIPS$_\text{edit}$ $\downarrow$ & Detail $\uparrow$ \\
\midrule
Point sampling  & 1.546 & 53.7 & 0.0537 & 0.9313 \\
Point sampling + visibility  & 0.664 & 68.3 & 0.0054 & 0.9619 \\
Footprints, without visibility          & 1.750 & 55.2 & 0.0540 & 0.9253 \\
\midrule
Footprints + visibility (full method)  & \textbf{0.558} & \textbf{72.9} & \textbf{0.0030} & \textbf{0.9774} \\
\bottomrule
\end{tabular}}
\end{table}
}

\newcommand{\admissionablation}{%
\begin{table}[t]
\centering
\caption{\textbf{Ablation of spectral admission and spatial generation freedom.}
We evaluate alternative admission criteria, the importance of spatial and frequency selectivity, and the contribution of frequency-selective composition on the London Face Dataset.}
\label{tab:admission_ablation}
\setlength{\tabcolsep}{3pt}
\resizebox{\linewidth}{!}{%
\begin{tabular}{l cc cc}
\toprule
& \multicolumn{2}{c}{Edit accuracy} & \multicolumn{2}{c}{Detail fidelity} \\
\cmidrule(lr){2-3} \cmidrule(lr){4-5}
Variant & CE (px)\ $\downarrow$ & CA@1px \,(\%) $\uparrow$ & LPIPS$_\text{edit}$ $\downarrow$ & Detail $\uparrow$ \\
\midrule
\multicolumn{5}{l}{\emph{Admission criterion}} \\
Geometry-only & 0.570 & 70.2 & 0.0061 & 0.9736 \\
Admit everything in support  & 0.567 & 70.4 & 0.0039 & 0.9681 \\
\midrule
\multicolumn{5}{l}{\emph{Spatial freedom and frequency bands}} \\
No spectral admission & 0.572 & 70.2 & 0.0035 & 0.9764\\
No spatial freedom  & 0.565 & 71.0 & 0.0040 & 0.9768 \\
Full-band reconstruction             & 0.603 & 68.7 & 0.0038 & 0.9678 \\
\midrule
Ours (full method)                   & \textbf{0.558} & \textbf{72.9} & \textbf{0.0030} & \textbf{0.9774} \\
\bottomrule
\end{tabular}}
\end{table}
}

\newcommand{\timebenchmark}{%
\begin{table}[t]
\centering
\caption{\textbf{Runtime breakdown of our method.}
All timings are measured on a single NVIDIA RTX A6000 GPU.
Per-image preprocessing is performed once and reused across all edits of the same source image. Generation times are reported as median (mean) values over the London Face Dataset evaluation set and include the FLUX.1 Kontext model loading overhead ($12$\,s), which can be avoided by keeping the model loaded in memory.}
\label{tab:runtime}
\small
\begin{tabular}{@{}llr@{}}
\toprule
Scope & Stage & Time (s) \\
\midrule
\multirow{4}{*}{\shortstack[l]{Once per\\photograph}}
  & Dense UV correspondences  & $24$ \\
  & SAM~3 masks               & $18$ \\
  \cmidrule(l){2-3}
  & Subtotal                  & $42$ \\
\midrule
\multirow{7}{*}{\shortstack[l]{Once per\\edit}}
  & Context plate     & $3$ \\
  & TPS displacement fields   & $10$ \\
  & Inverse refinement and boundary matte & $3$ \\
  & Geometric preparation & $18$ \\
  & Generation and constrained fits & $75$ ($86$) \\
  \cmidrule(l){2-3}
  & Subtotal                  & $\approx 110$ \\
\midrule
\multicolumn{2}{@{}l}{First edit of a photograph}   & $\approx 150$ \\
\multicolumn{2}{@{}l}{Each further edit of the same photograph} & $\approx 110$ \\
\bottomrule
\end{tabular}
\end{table}
}
\newcommand{\methodfigure}{
\begin{figure*}
    \centering \includegraphics[width=\textwidth]{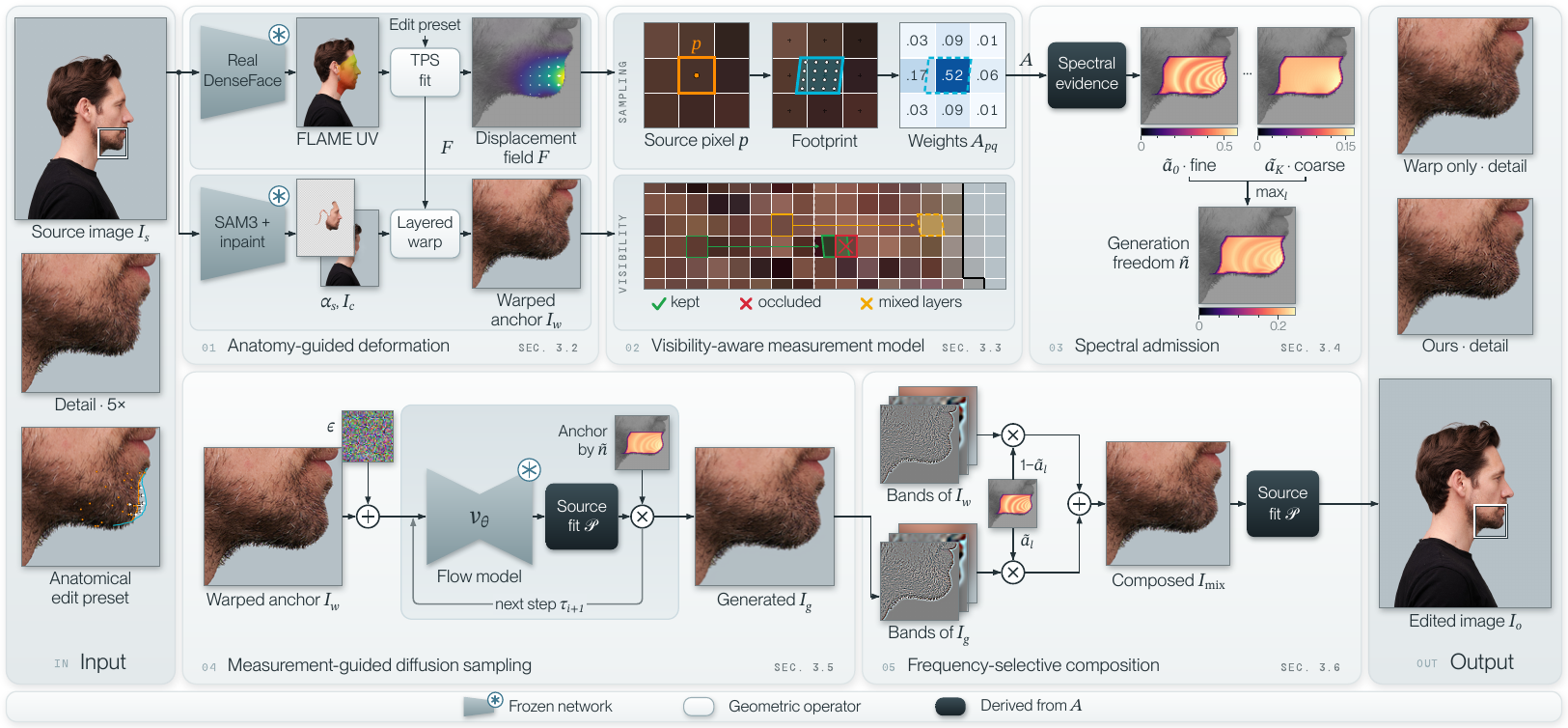}
     \caption{\textbf{Overview of our method.} Given a source image $I_s$ and an anatomical edit preset, we build the displacement field $F$ and a layered warp to obtain the warped source anchor $I_w$. The visibility-aware measurement operator $A$ relates each visible source pixel to its deformed footprint and yields the spectral admission maps $\widetilde a_l$ and the generation freedom $\widetilde n$. During sampling of a frozen flow-matching model, $\widetilde n$ controls where detail is generated, and the source fit $\mathcal P$ keeps each iteration consistent with the source. Finally, $\widetilde a_l$ blends $I_w$ and the generated image $I_g$ per frequency band, and a last fit gives the edited image $I_o$.
    }
    \label{fig:method}
\end{figure*}
}

\newcommand{\mainqualitativefigure}{
\begin{figure*}
    
    \centering \includegraphics[width=\textwidth]{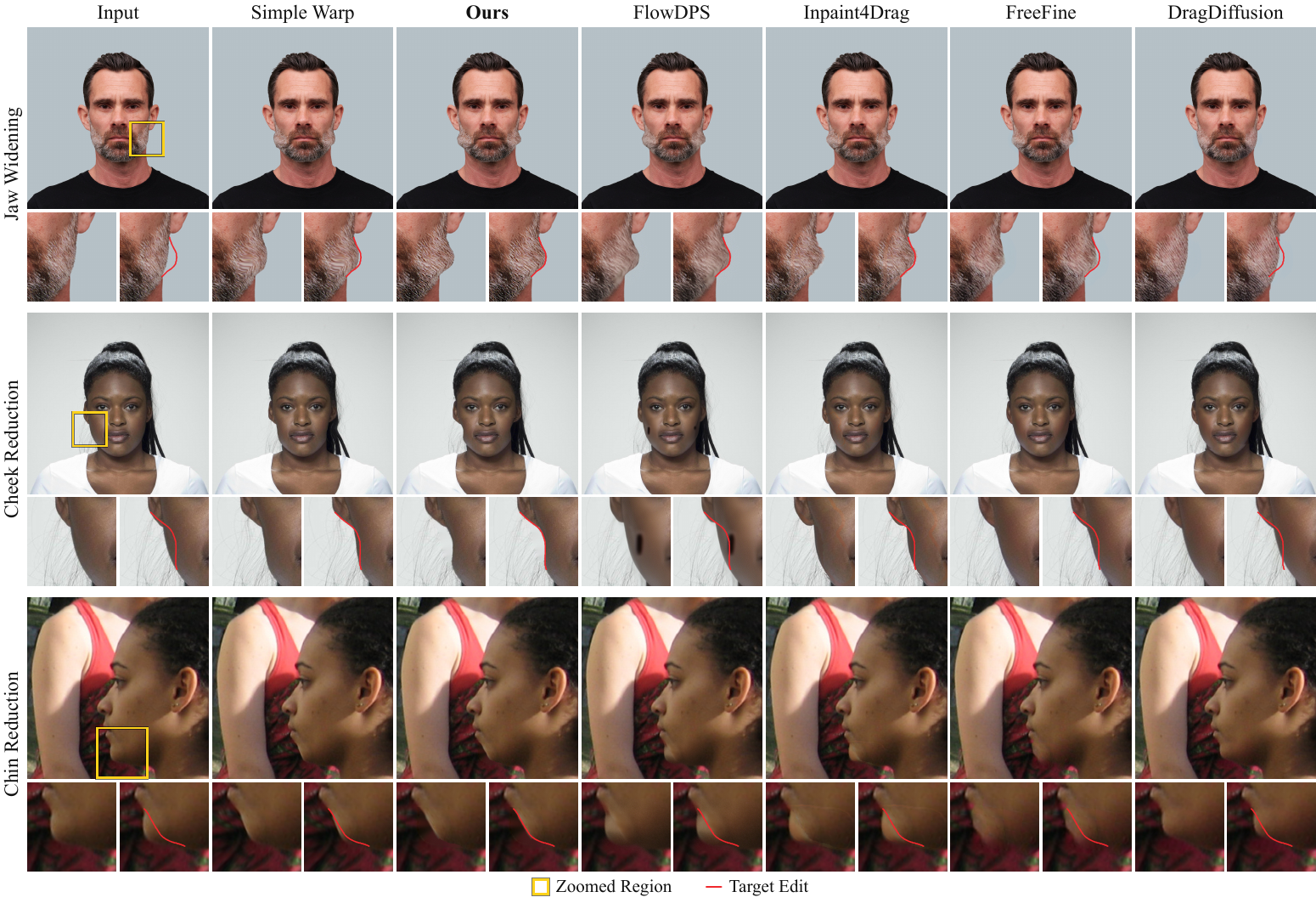}
    \vspace{-20pt}
    \caption{\textbf{Qualitative comparison.} We compare our method against a simple warp of the source image, FlowDPS~\cite{kim2025flowdps}, Inpaint4Drag~\cite{lu2025inpaint4drag}, FreeFine~\cite{zhu2025training}, and DragDiffusion~\cite{shi2024dragdiffusion}. Yellow box shows the zoomed region without and with the target contour (red). The differences are visible in the beard hairs (jaw widening), the cheek hairs (cheek reduction), and the chin outline against the background (chin reduction).}
    \label{fig:qualitative_results}
\end{figure*}
}

\newcommand{\nonfacialresults}{
\begin{figure*}
    \centering \includegraphics[width=\textwidth]{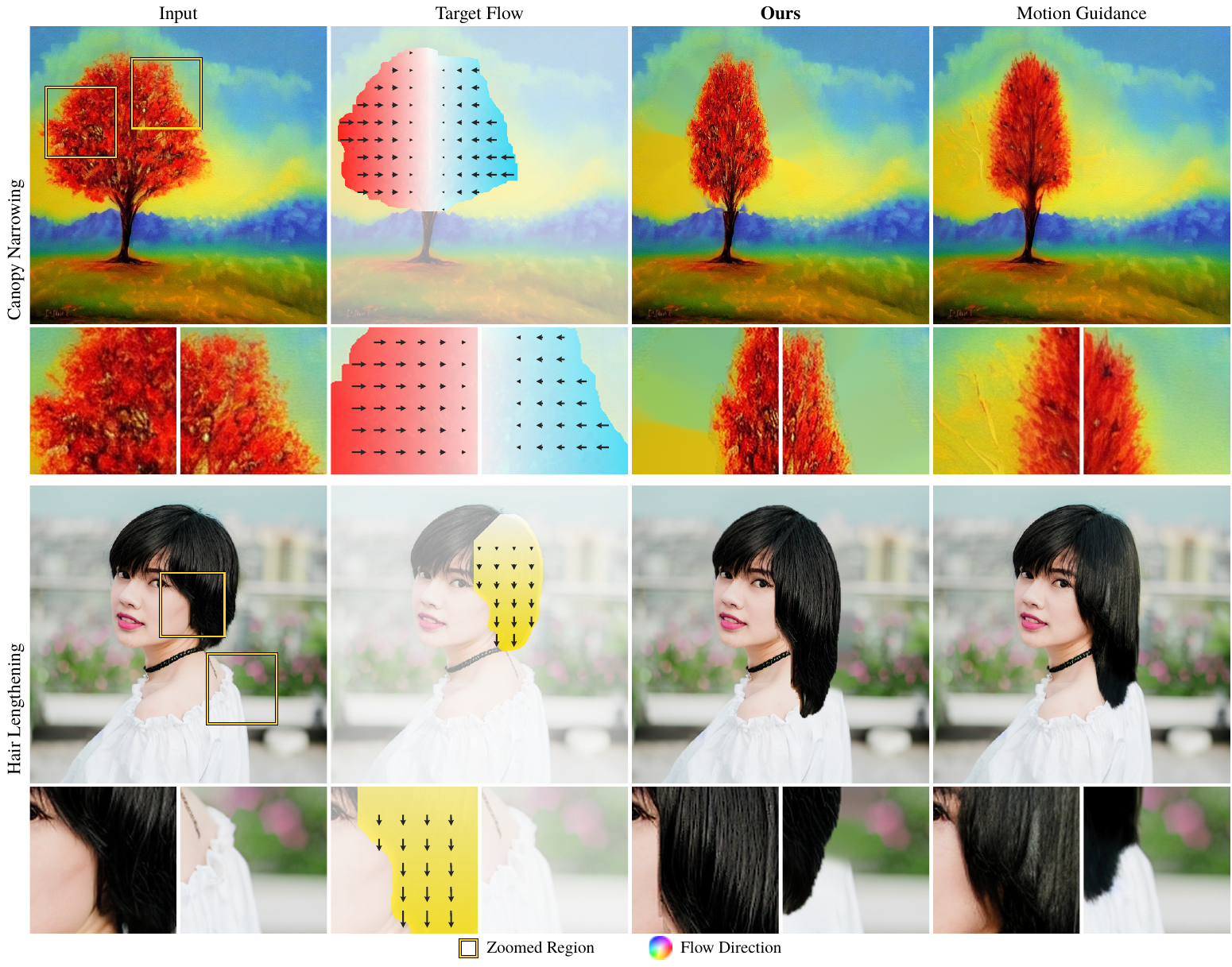}
    \caption{\textbf{Generalisation beyond facial images.}
    We compare our method with Motion Guidance~\cite{geng2024motion}
    on non-facial examples from the Motion Guidance example set,
    using the same dense target flow as the edit specification
    (visualised over the faded input; arrows indicate direction and
    relative magnitude). Zoomed crops follow the left-to-right order
    of the boxes in the input. In \emph{Canopy Narrowing}, Motion
    Guidance blurs foliage structure and introduces streaking artifacts,
    whereas our method better preserves the painterly canopy texture.
    In \emph{Hair Lengthening}, Motion Guidance produces a flatter,
    cut-out boundary against the shoulder, whereas our method
    generates finer strand-level detail with smoother integration
    into the surrounding region.}
    \label{fig:nonfacialresults}
\end{figure*}
}

\newcommand{\nativeeditingmethodone}{
\begin{figure*}
    \centering \includegraphics[width=\textwidth]{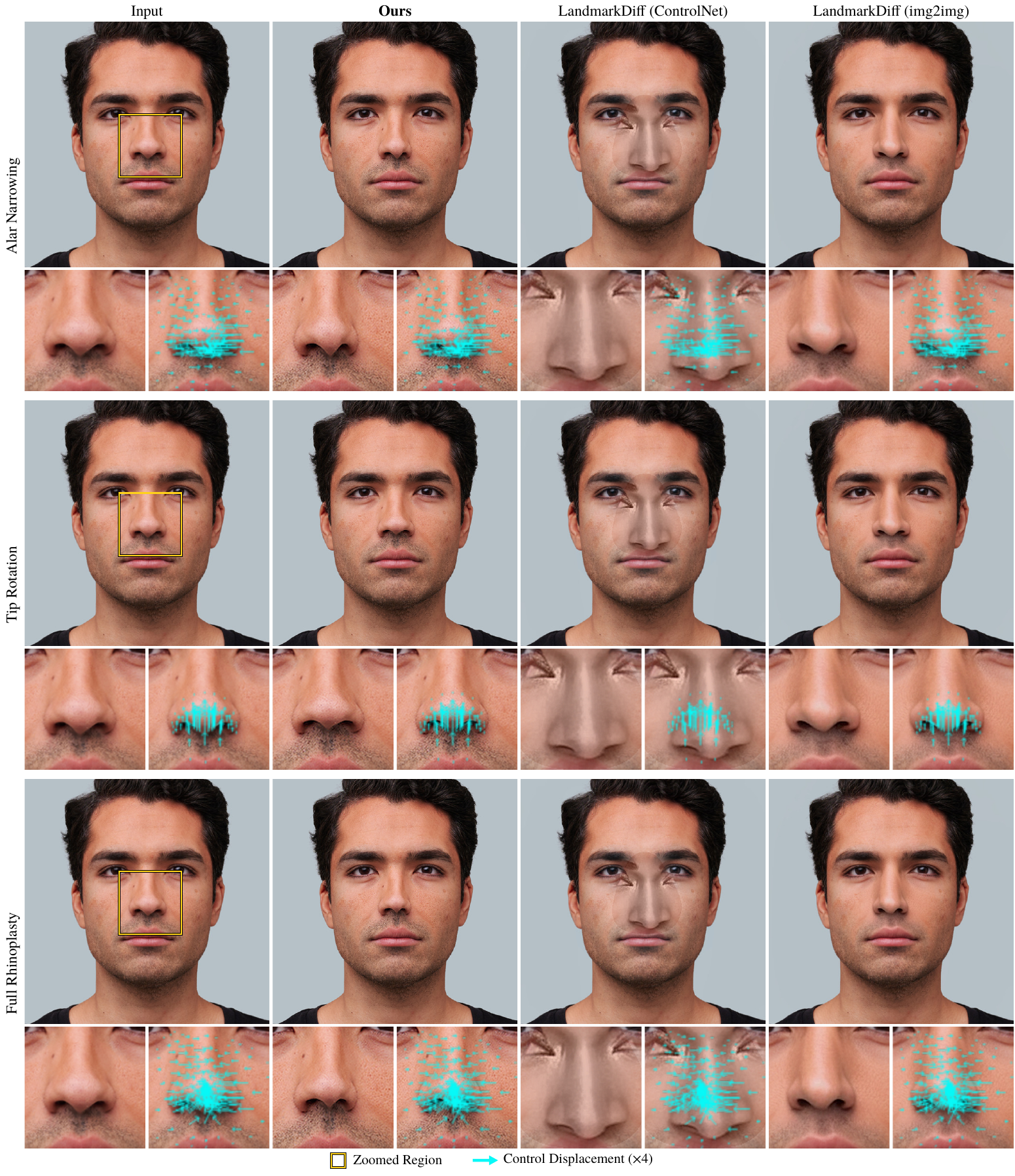}
    \caption{\textbf{Qualitative comparison on rhinoplasty edits (Subject 1).}
    Rows show alar narrowing, tip rotation, and full rhinoplasty (alar, tip, and bridge),
    all driven by the same LandmarkDiff \cite{landmarkdiff2026} landmark displacements.
    Under each image, the left crop shows the zoomed region and the right crop overlays the
    TPS control displacements (magnified $\times4$) at their source positions.
    LandmarkDiff (ControlNet) regenerates the whole nose region, producing a desaturated,
    hallucinated nose and artifacts around the eyes.
    LandmarkDiff (img2img) stays closer to the input but over-smooths skin texture and facial hair.
    Ours follows the controls while preserving pores, stubble, and shading outside the edit.}
    \label{fig:nativeeditingmethodone}
\end{figure*}
}

\newcommand{\nativeeditingmethodtwo}{
\begin{figure*}
    \centering \includegraphics[width=\textwidth]{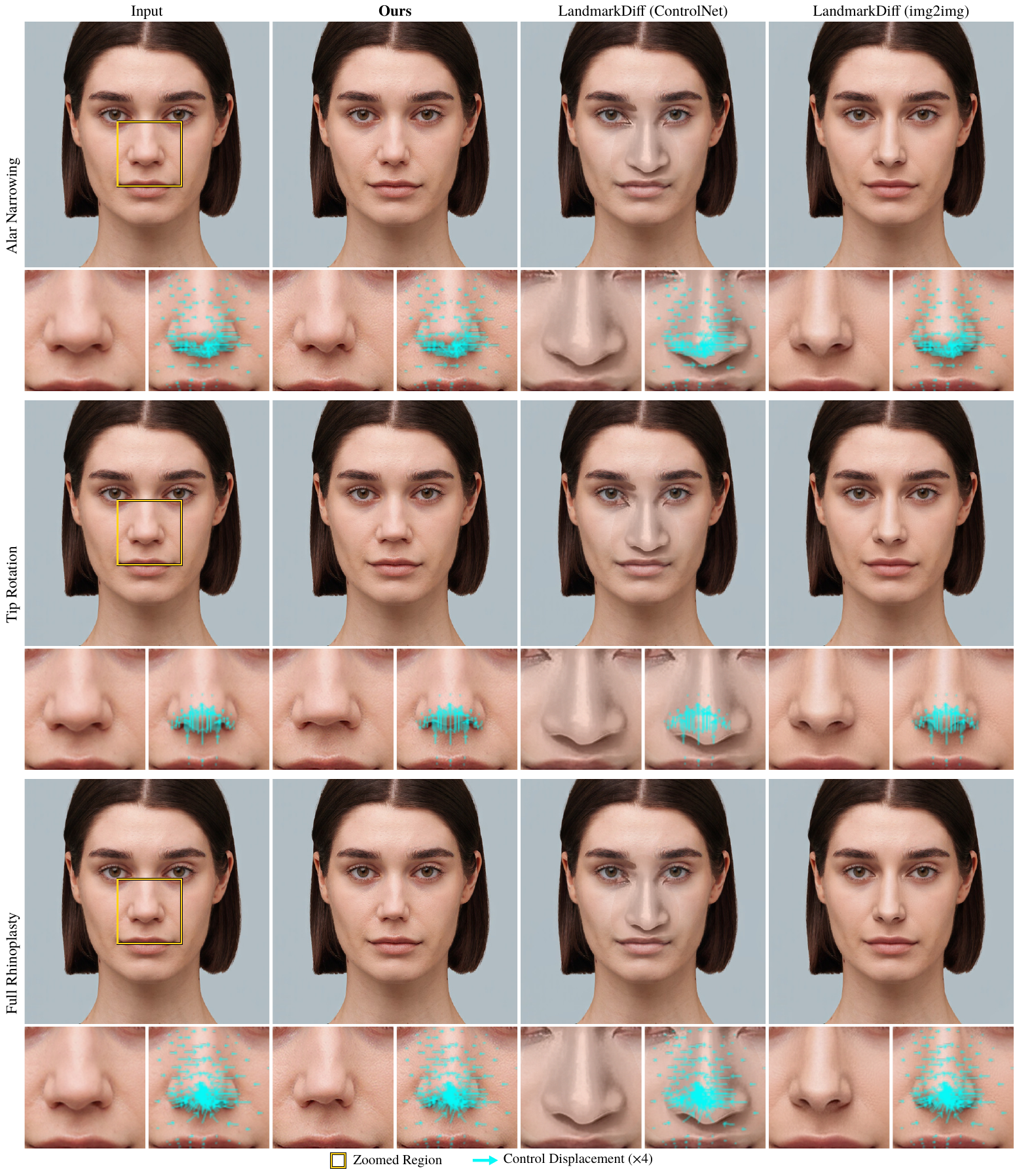}
    \vspace{5px}
    \caption{\textbf{Qualitative comparison on rhinoplasty edits (Subject 2).}
    Same setup as \cref{fig:nativeeditingmethodone}.
    LandmarkDiff (ControlNet) again replaces the nose with a smooth, mismatched surface and alters the eye region.
    LandmarkDiff (img2img) washes out fine skin texture.
    Ours applies the alar, tip, and full rhinoplasty edits while keeping the subject's skin detail and identity intact.}
    \label{fig:nativeeditingmethodtwo}
\end{figure*}
}

\newcommand{\alledits}{
\begin{figure*}
    \centering \includegraphics[width=\textwidth]{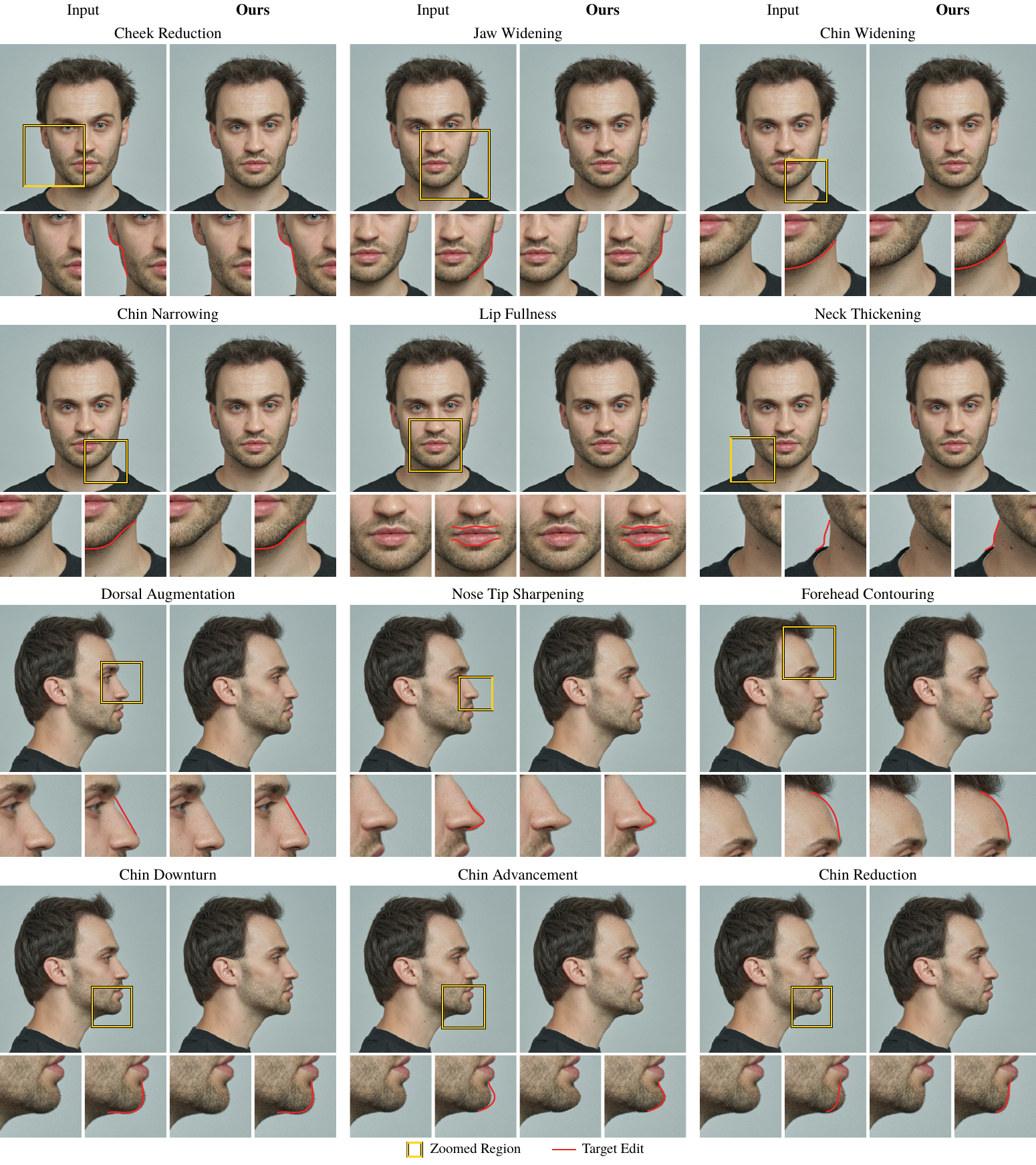}
    \vspace{-5pt}
    \caption{\textbf{Qualitative results across twelve anatomical edits.}
    The first two rows show frontal edits, while the last two rows
    show profile edits of the same subject. For each input and edited
    image, we provide enlarged crops of the highlighted region
    with and without the prescribed target contour (red).
    Our method closely follows the target geometry across diverse
    anatomical regions and deformation magnitudes while preserving
    fine facial details and surrounding appearance.}
    \label{fig:alledits}
\end{figure*}
}

\newcommand{\failurecases}{
\begin{figure*}
    \centering 
    \setlength{\abovecaptionskip}{2pt}
    \includegraphics[width=\textwidth]{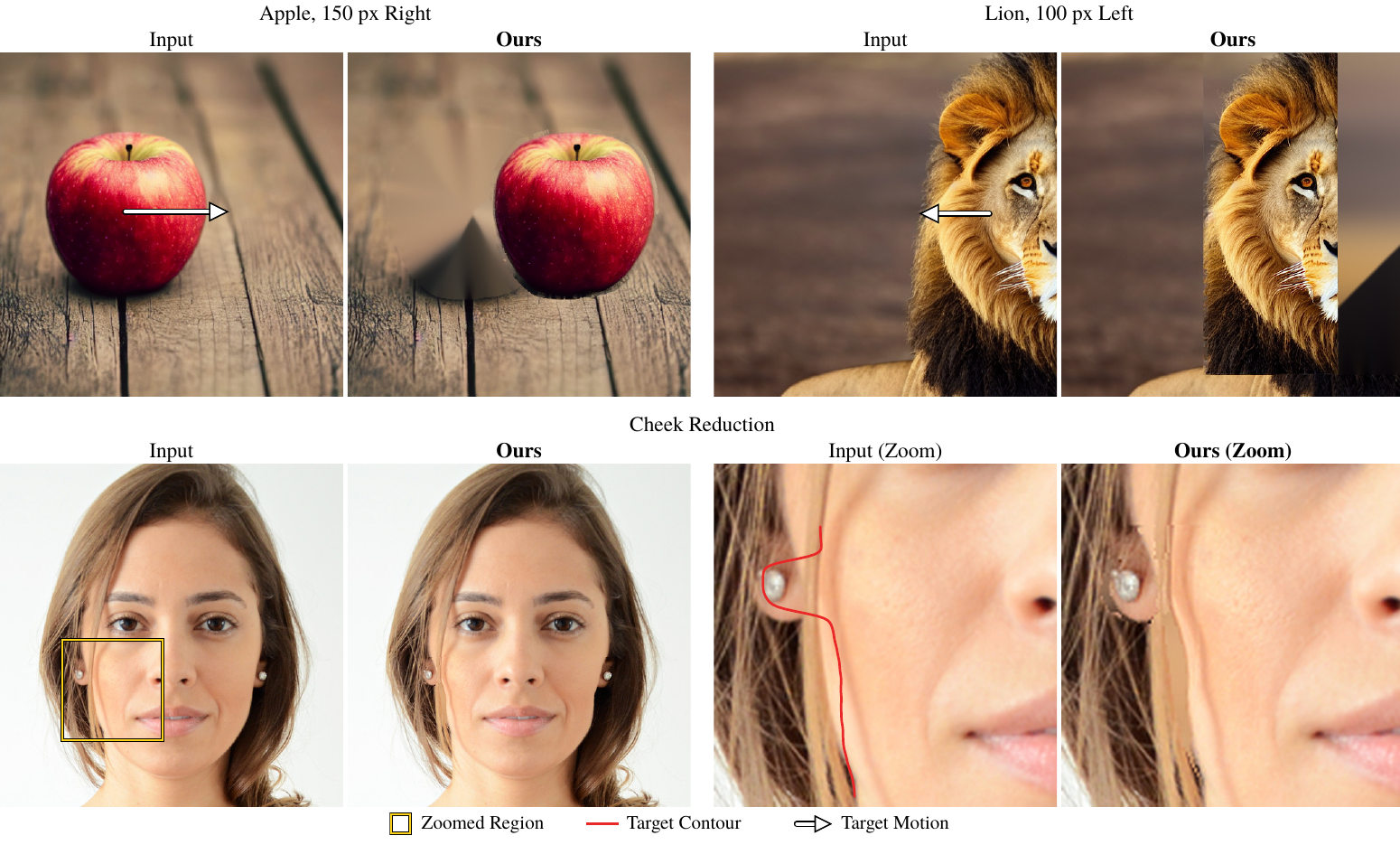}
    \caption{\textbf{Representative failure cases.}
    \emph{Top:} Large object translations from the Motion
    Guidance~\cite{geng2024motion} example set expose background
    regions that classical inpainting cannot reliably reconstruct.
    Inaccurate motion support additionally introduces visible
    boundaries in the lion example.
    \emph{Bottom:} During cheek reduction, overlapping hair and
    an earring interfere with facial contour estimation, resulting
    in unintended deformation of surrounding structures.
    These examples highlight the sensitivity of our framework
    to background completion, geometric control, and surface
    visibility estimates.}
    \label{fig:failurecases}
\end{figure*}
}

\newcommand{\datasetqualone}{
\begin{figure*}
    \centering \includegraphics[width=\textwidth]{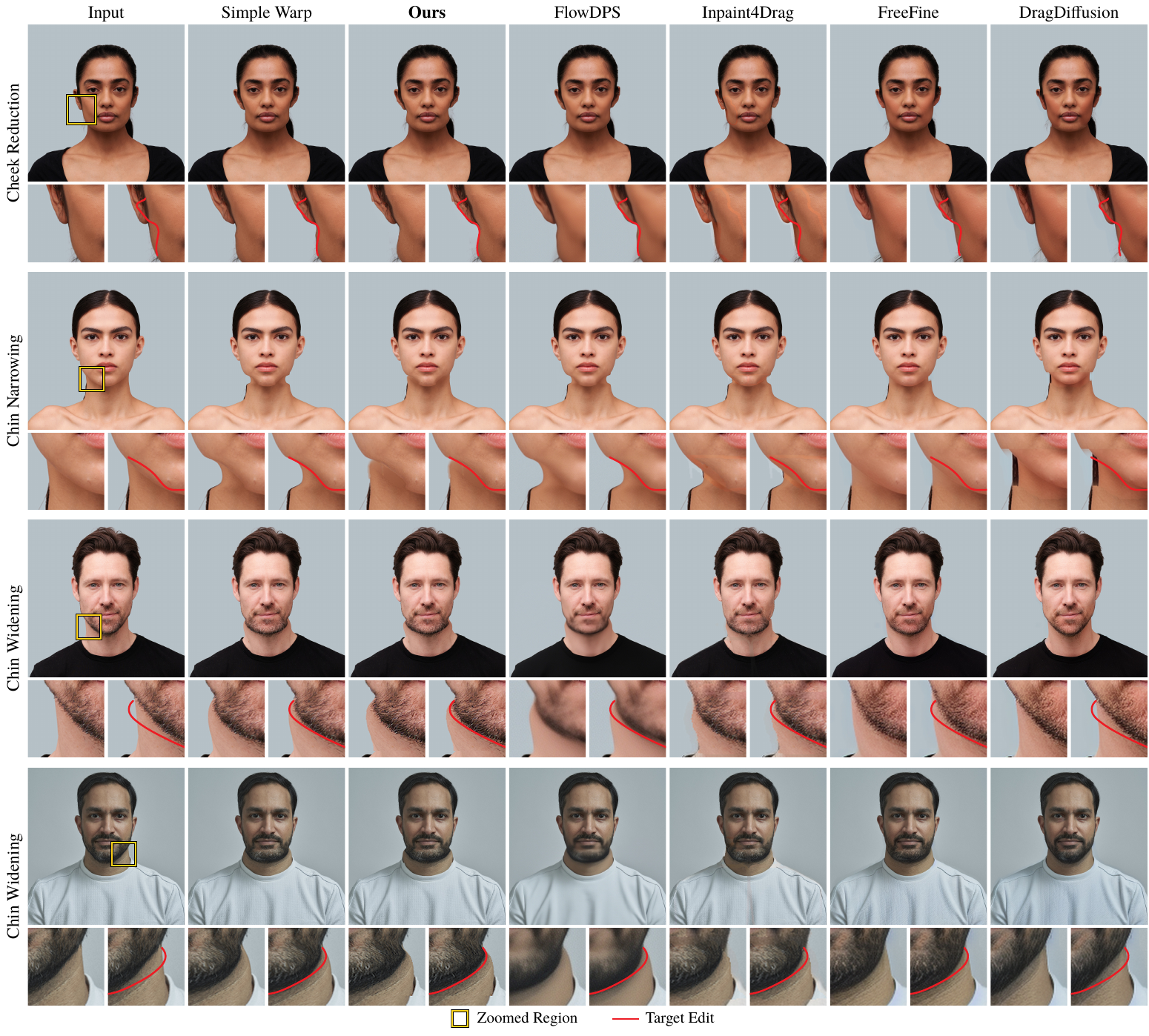}
    \caption{\textbf{Qualitative comparisons on the self-collected dataset.}
    We present challenging facial edits with large deformation
    magnitudes. Our method closely follows the prescribed target
    contours (red) while preserving fine skin texture and facial
    hair, particularly in substantially enlarged or compressed regions.}
    \label{fig:datasetqualone}
\end{figure*}
}

\newcommand{\datasetqualtwo}{
\begin{figure*}
    \centering \includegraphics[width=\textwidth]{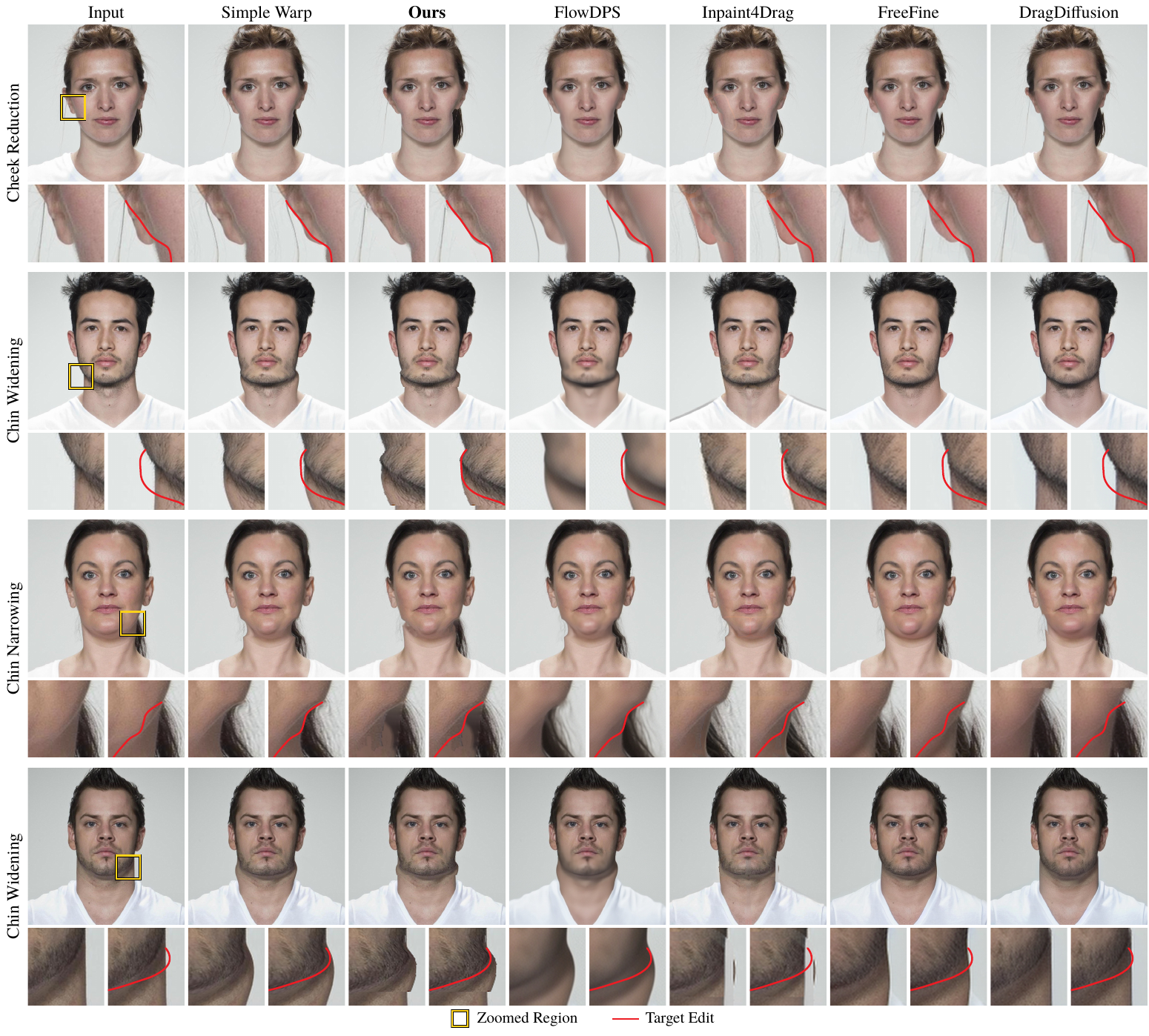}
    \caption{\textbf{Qualitative comparisons on the London Face Dataset.}
    Under large-magnitude geometric edits, our method achieves
    accurate contour alignment while preserving source-specific
    facial details and surrounding appearance.}
    \label{fig:datasetqualtwo}
\end{figure*}
}

\newcommand{\datasetqualthree}{
\begin{figure*}
    \centering \includegraphics[width=\textwidth]{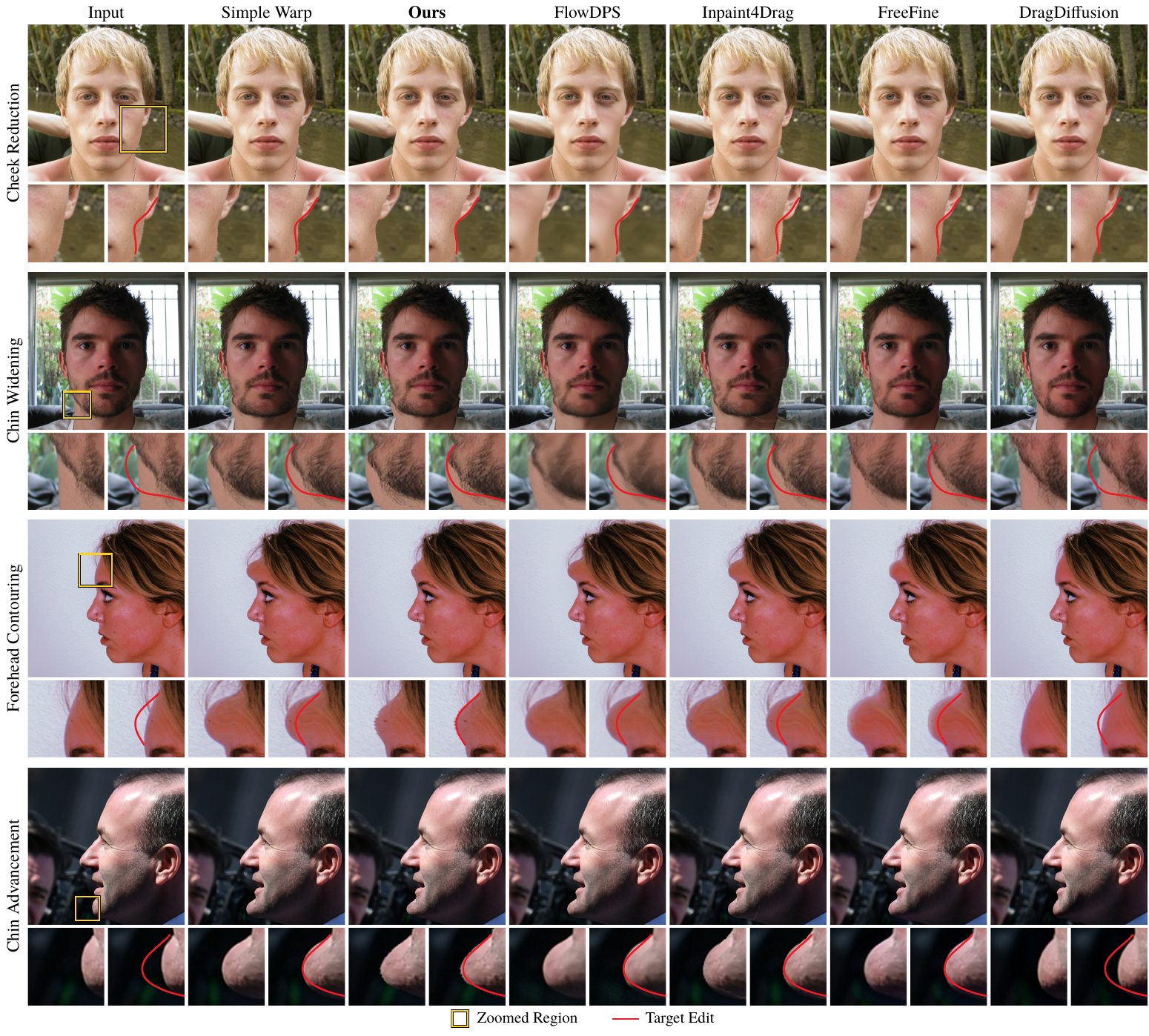}
    \caption{\textbf{Qualitative comparisons on FFHQ and LPFF.}
    We evaluate challenging geometric edits across diverse facial
    appearances, viewpoints, lighting conditions, and backgrounds.
    Our method maintains precise geometric control while preserving
    fine facial details under substantial local deformation.}
    \label{fig:datasetqualthree}
\end{figure*}
}

\newcommand{\allbaselines}{
\begin{figure*}
    \centering \includegraphics[width=0.95\textwidth]{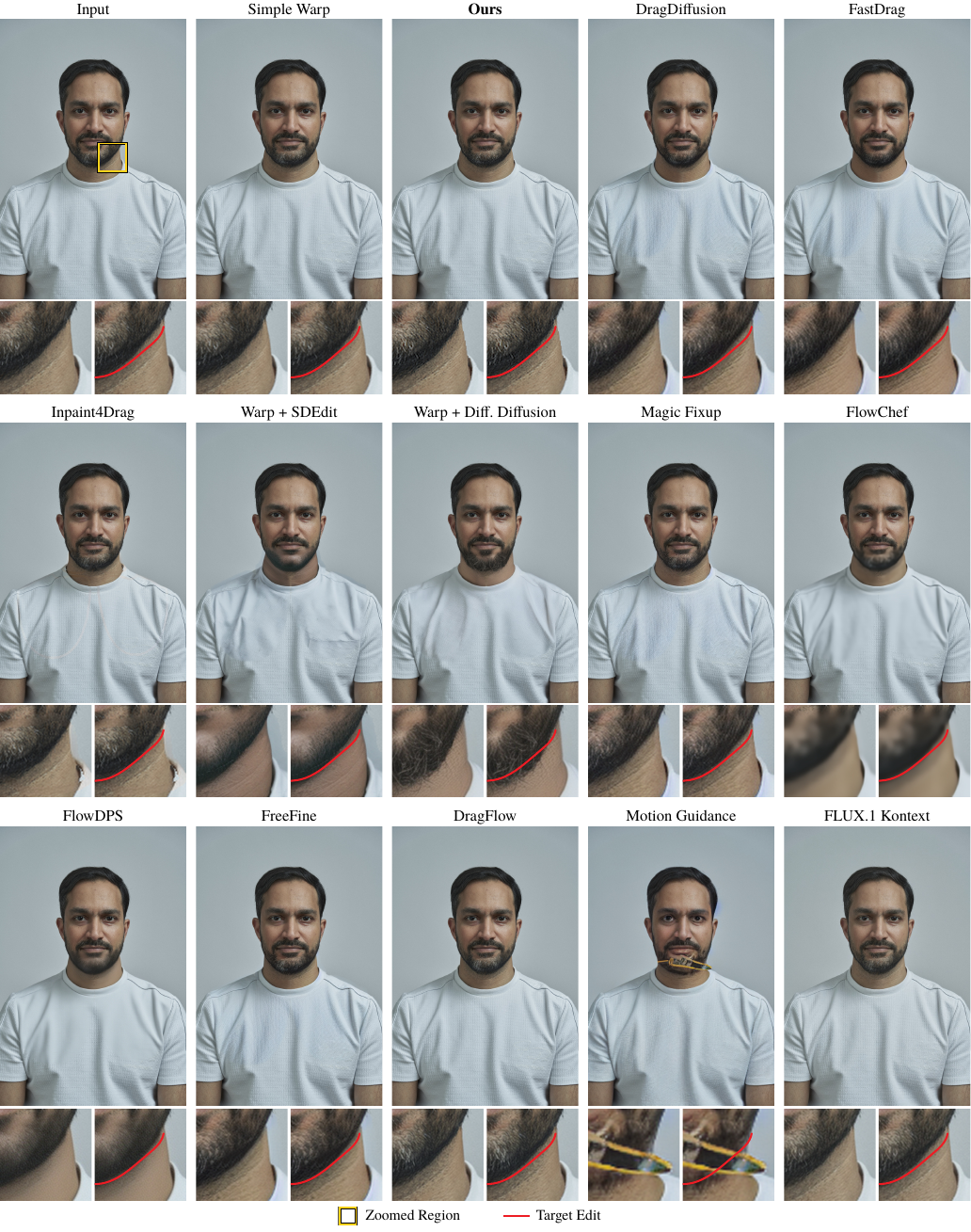}
    \vspace{-10pt}
    \caption{\textbf{Extended qualitative comparison with baselines.}
    We compare our method against twelve image-editing baselines
    and a simple geometric warp on a representative chin widening
    edit from the self-collected dataset. For each result, we provide
    enlarged crops with and without the prescribed target contour
    (red). Our method closely follows the target geometry while
    preserving fine facial hair and surrounding appearance.}
    \label{fig:allbaselines}
\end{figure*}
}

\newcommand{\ablationfigure}{
\begin{figure*}
    \centering
    \includegraphics[width=\textwidth]{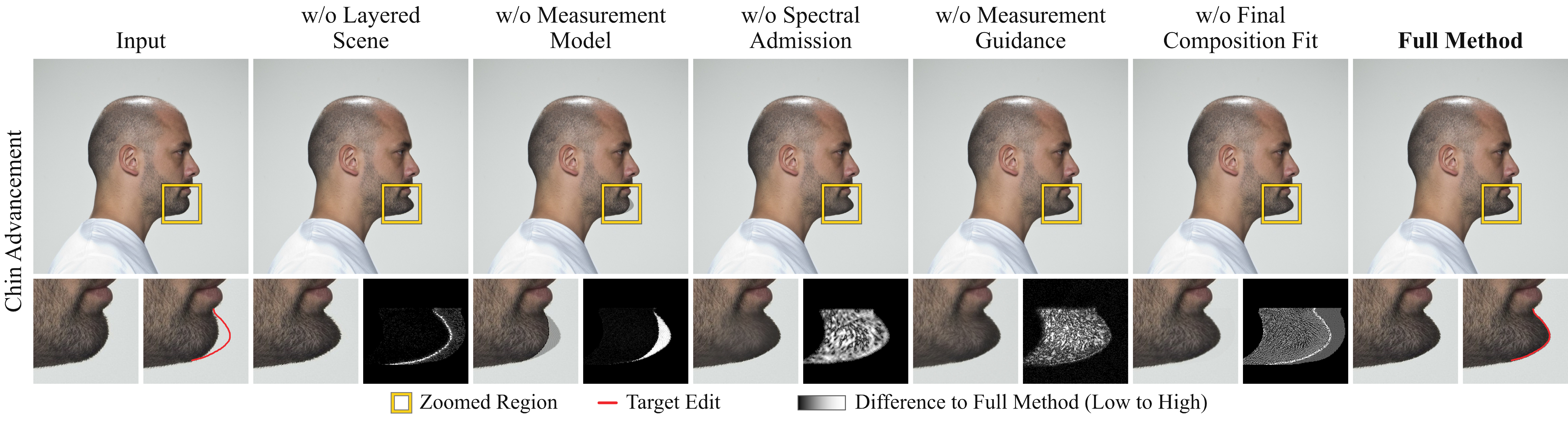}
    \vspace{-20pt}
    \caption{\textbf{Ablation study.} We disable one component of our method at a time on chin advancement edit and show the zoomed region (yellow box) next to its difference to the full method. Without the measurement model, streaking artefacts appear in the advanced chin region, and without spectral admission or measurement guidance, the synthesised details differ across the entire edited region.}
    \label{fig:ablationfigure}
\end{figure*}
}

\newcommand{\userstudyfigure}{
\begin{figure*}
    \centering \includegraphics[width=\textwidth]{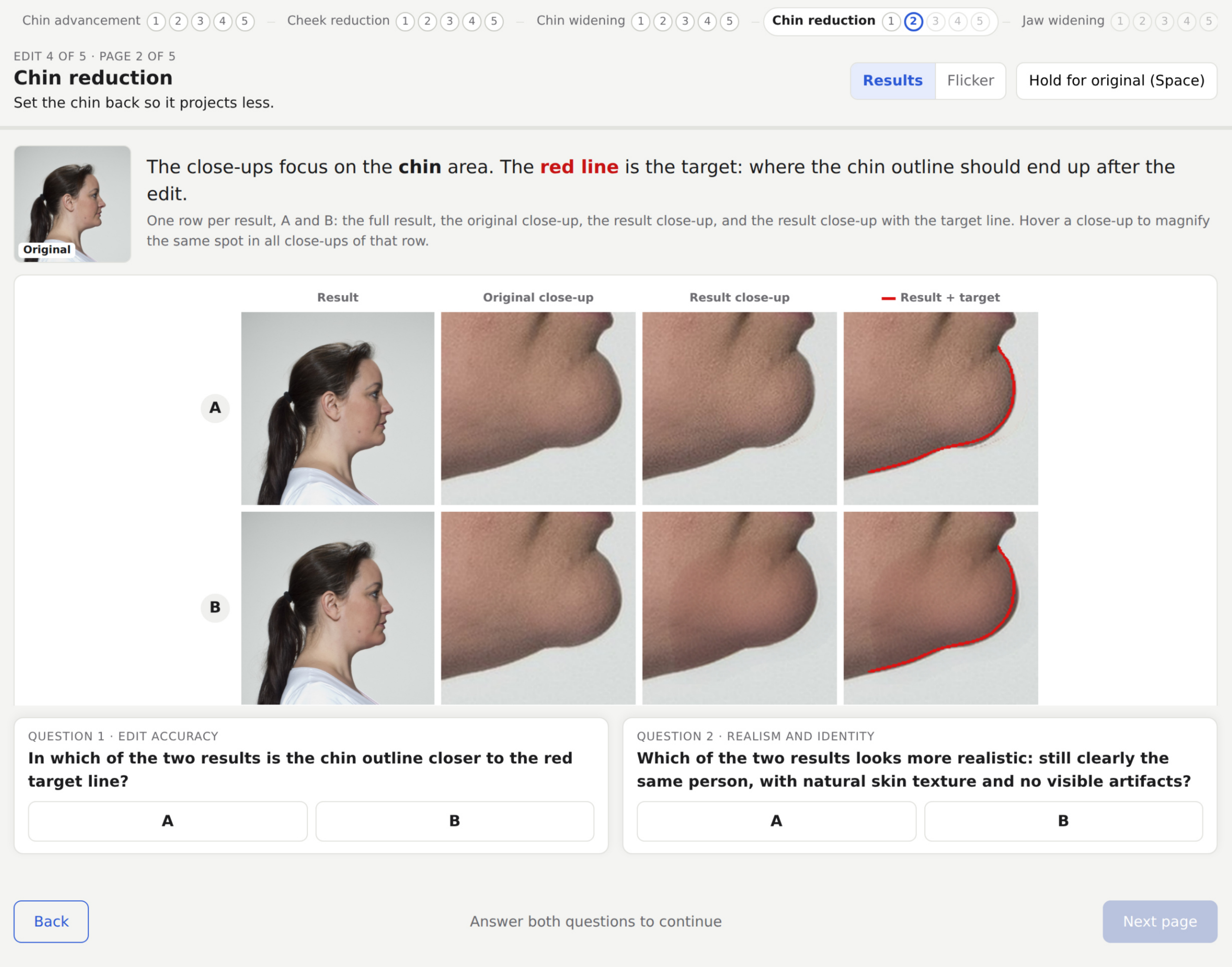}
    \caption{\textbf{User study interface.} One comparison page for a chin reduction. The original photo is shown at the top. Each result (A and B) is shown as the full image, the original close-up, the result close-up, and the result close-up with the target contour (red), followed by the two questions. Here, A is our method, and B is DragDiffusion~\cite{shi2024dragdiffusion}; the order is randomised on every page.}
    \label{fig:user_study_interface}
\end{figure*}
}

\newcommand{\supppresettransfer}{
\begin{figure*}[t]
    \centering
    \includegraphics[width=\textwidth]{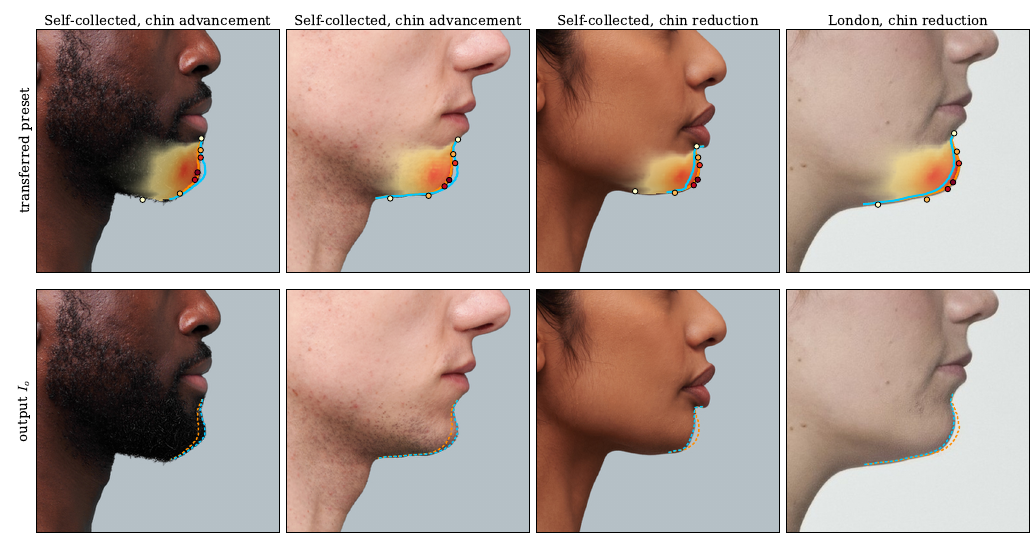}
    \caption{\textbf{One preset file, four subjects.} Top: the canonical
    amplitude $a$ painted at the visible surface points predicted by
    RealDenseFace, the ridge vertices, and the SAM chin outline (orange)
    with its target (cyan). Bottom: output $I_o$ with the source outline
    (orange) and the outline reached by the image TPS (cyan). Chin
    advancement and chin reduction use the same file with opposite
    signs of the displacement.}
    \label{fig:supp_preset_transfer}
\end{figure*}
}

\twocolumn[{%
    \renewcommand\twocolumn[1][]{#1}%
    \maketitle
    \centering
    \includegraphics[width=\linewidth,trim=5 8 5 6,clip]{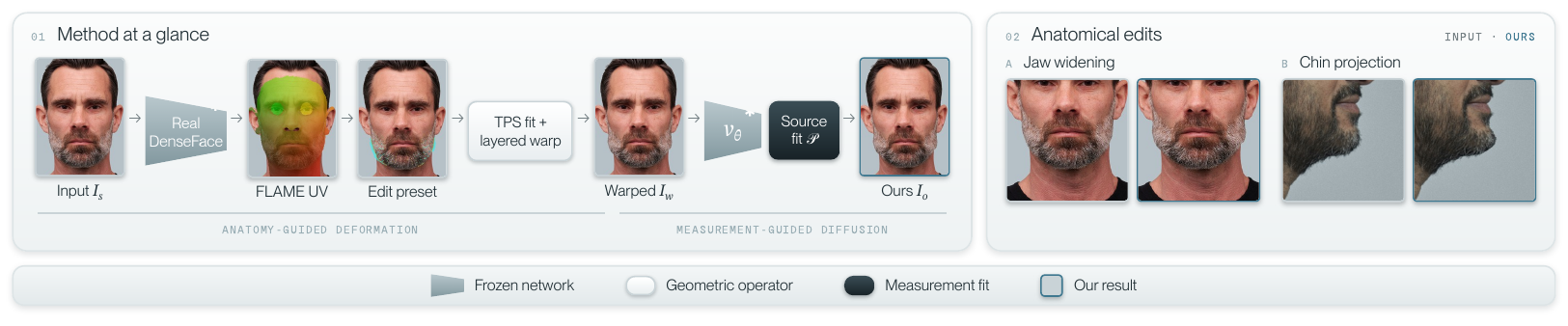}
    \captionsetup{skip=2pt}
    \captionof{figure}{\textbf{Fine-grained geometric facial editing with \methodname.} \emph{Left:} An anatomical edit preset is transferred to the input and applied as a layered warp; a frozen flow-matching model, fitted to the source at every step, adds only the detail the warp cannot supply. \emph{Right:} Input and our result for jaw widening and chin projection, with the contour moved as prescribed and source detail preserved.}
    \label{fig:teaser}
    \par\vspace{8pt}}]

\begin{abstract}
Aesthetic procedure previews and portrait retouching call for edits,
such as narrowing the nose or advancing the chin, that move a facial
contour by only a few pixels. Classical warps follow the prescribed
displacement but blur stretched texture; generative editors synthesise
detail but may miss the target contour, and warp-then-refine methods
decide per region, not per spatial scale, where the warped source can
be trusted. We introduce \methodname, a training-free method that
casts facial geometry editing as an inverse problem under a prescribed
deformation: each visible source pixel constrains the average colour
over its deformed footprint in the edited image. The frequency
responses of these footprints indicate how strongly the source
constrains each spatial scale at each location; a stretched region,
for example, may retain broad shading, but not individual pores. This
estimate guides both sampling with a frozen flow-matching model and
per-band blending of warped and generated detail. Against the best baseline on each metric, \methodname{} reduces contour error by 62\% and LPIPS within the edited region by 65\%, and is preferred in 78\% of
user-study comparisons.
\end{abstract}

\section{Introduction}
\label{sec:intro}

Precise facial geometry editing underlies applications such as previewing aesthetic procedures~\cite{agarwal2026envisage} and portrait retouching.
Edits such as narrowing the nose or advancing the chin move a facial contour by only a few pixels, so a one-pixel error is a substantial fraction of the intended change. At the same time, the portrait must still preserve the person's identity and facial detail.
Classical image warps~\cite{beier1992feature,bookstein1989principal,schaefer2006image} and the facial reshaping methods built on them~\cite{leyvand2008data,zhao2018parametric,tang2021parametric} apply the prescribed deformation by resampling the source, which blurs the enlarged texture and leaves newly exposed surfaces without source samples.
Editing through a GAN latent code or a fitted 3D head model~\cite{tewari2020stylerig,hong2022headnerf,mendiratta2026grmm,sun2022ide} preserves only the source detail captured by that representation.
Text instructions~\cite{labs2025flux,wu2025qwen} specify shape only indirectly, and drag and motion-guided editors~\cite{pan2023drag,shi2024dragdiffusion,geng2024motion,zhou2026dragflow} can deviate from the requested displacement or alter nearby detail.
Warp-then-refine methods~\cite{lu2025inpaint4drag,zhu2025training,pu2026evidence,agarwal2026envisage} establish the target geometry with an initial warp and use generation to complete the result.

These methods leave a key question open: once the target geometry is established, what does the source image still determine, and what must be generated?
Warp-then-refine methods answer per region, labelling each to preserve, refine, or inpaint.
However, within a single stretched region, the source may still constrain broad colour and shading while undersampling fine skin texture or facial hair.
We therefore estimate, at each edited location, the spatial frequencies that the visible source samples still constrain.

We formulate geometric facial editing as an \emph{inverse problem under
prescribed geometry}. The unknown is the edited image, and the source
pixels that remain visible after the edit are its measurements: under
the deformation, each maps to a small \emph{footprint} in the edited
image, whose average colour should match the source pixel. These
footprint averages constrain the reconstruction, and the frequency
response of each footprint indicates where and at which scales the
source restricts detail only weakly.

The resulting measurement operator serves two purposes. At every
sampling step of a frozen flow-matching model~\cite{labs2025flux}, we
fit the decoded estimate to the source measurements, while the
operator's coverage and frequency response determine when each
location is released from the warped source. After sampling, the same
analysis gives per-band weights for blending the warped and generated
images. Edits are defined once in the canonical UV space of
FLAME~\cite{10.1145/3130800.3130813} and transferred to each portrait,
and a layered foreground--background representation keeps the colours
outside the edit region fixed. The procedure is training-free and
applies unchanged to multiple pretrained editors (\cref{fig:teaser}).

On 360 portraits from four datasets and against 13 baselines, our
method reduces contour error by 62\% and LPIPS inside the edited
region by 65\% relative to the best baseline on each metric, and is
preferred in 78\% of user-study comparisons.

In summary, our contributions are:
\begin{itemize}
    \item A formulation of geometric facial editing as an inverse
    problem under prescribed geometry, with a visibility-aware
    measurement model built on deformed source-pixel footprints.
    \item A spectral admission scheme that derives from this model,
    per pixel and frequency band, which details the source still
    constrains.
    \item A training-free method that uses this estimate to guide both
    the sampling of a frozen flow-matching model and the
    frequency-selective blending of warped and generated detail.
\end{itemize}
\section{Related Work}
\label{sec:related_works}
\noindent\textbf{Facial Geometry Editing.}
Warp-based reshaping derives a dense image warp from displaced 2D
landmarks~\cite{leyvand2008data}, a reformed 3D face
model~\cite{zhao2018parametric,tang2021parametric}, or face parsing
maps~\cite{li2024face}. Such warps follow the prescribed geometry but
only transport existing texture; Geng et al.~\cite{geng2018warp}
therefore add a conditional GAN that synthesises detail after the warp.
Latent-space editors modify the code of a pretrained
StyleGAN~\cite{karras2019style,karras2020analyzing}, e.g., by mapping
3D Morphable Model~\cite{10.1145/311535.311556} controls to latent
edits~\cite{tewari2020stylerig,tewari2020pie} or by predicting edits
that adjust landmark-based measurements~\cite{strohm2026up}.
Model-based editors fit a parametric head
model~\cite{hong2022headnerf,mendiratta2026grmm} or an editable
tri-plane generator~\cite{sun2022ide,chan2022efficient} to the photo.
Both re-synthesise the output and therefore preserve only the source
detail that their representation captures. Diffusion-based face
editors condition on facial renderings~\cite{ding2023diffusionrig,wei2025towards}
or tokenised landmarks~\cite{zhang2026lato}, mainly to control
expression, pose and lighting rather than local shape. Closest to our
application, Envisage~\cite{agarwal2026envisage} visualises rhinoplasty
with a thin-plate spline (TPS)~\cite{bookstein1989principal} pre-warp
and depth-conditioned regeneration of the surgical region, without a
constraint that ties the result to the source pixels. In contrast, we
keep the prescribed deformation as the geometric target and constrain
appearance directly with the source, admitting generated detail only
where the source leaves the result unconstrained.

\noindent\textbf{Geometry-Guided Image Editing.}
Diffusion and flow
editors~\cite{meng2022sdedit,hertz2023prompt,kulikov2025flowedit,brooks2023instructpix2pix,sheynin2024emuedit}
are mainly driven by text, which specifies shape only indirectly, e.g.,
for resizing an object~\cite{wang2025genspace}. Drag and motion-guided
editors accept explicit geometric input, such as handle--target
points~\cite{pan2023drag,shi2024dragdiffusion}, a dense flow
field~\cite{geng2024motion}, region-based
supervision~\cite{zhou2026dragflow}, or a correspondence map that
guides attention~\cite{yin2026lazydrag}. The motion input steers the
generation rather than fixing the output geometry, so the edited
contour can end up away from the requested position. Classical
warps~\cite{beier1992feature,bookstein1989principal,schaefer2006image,heckbert1989fundamentals}
fix the geometry but cannot provide the detail that the source lacks.
Warp-then-refine methods combine the two:
Inpaint4Drag~\cite{lu2025inpaint4drag} and
FreeFine~\cite{zhu2025training}, which takes the deformation field as
input, move the content to its target and inpaint the vacated region,
while MoRe-Drag~\cite{pu2026evidence} treats the warped image as coarse
motion evidence and updates refinement, inpainting, and anchor regions
separately. These methods decide per region whether to preserve,
refine, or inpaint; we also anchor to the warped image but decide per
location and spatial scale, from the frequency response of the deformed
source-pixel footprints.

\noindent\textbf{Constrained Diffusion Sampling.}
Spatial conditions restrict where a sampler may change an image, by
inserting noise-matched observations~\cite{lugmayr2022repaint},
blending latents~\cite{avrahami2023blended}, reusing background
attention keys and values~\cite{zhu2025kvedit}, or releasing each pixel
according to a supplied strength map~\cite{levin2025differential}.
Inverse-problem solvers instead constrain what the result must agree
with under a linear measurement operator, through guidance in
diffusion~\cite{chung2023diffusion,song2023pigdm} or flow
models~\cite{pokle2024otode,kim2025flowdps,patel2025flowchef},
range-space or SVD-based
projection~\cite{wang2023ddnm,kawar2022denoising}, alternating
data-fidelity updates~\cite{zhu2023denoising}, or image-space
correction in latent solvers~\cite{chung2024prompt,wu2026hybrid}. We
derive both types of constraint from a single operator, built on
pixel-area observation models from multi-frame
super-resolution~\cite{elad1997restoration,baker2002limits}: it
supplies the measurements for an image-space fit at every step, and its
coverage and frequency response replace the user-supplied strength map.

\noindent\textbf{Frequency-Aware Image Editing.}
Diffusion methods apply frequency decomposition during generation, by
conditioning on the low frequencies of a
reference~\cite{choi2021ilvr}, fixing a chosen linear
component~\cite{geng2024factorized}, filtering the editing
guidance~\cite{wu2024freediff}, progressively admitting higher
measurement frequencies~\cite{thaker2025frequency}, or modulating
high-frequency feature injection~\cite{liao2026freqedit}. In image
warping, SRWarp~\cite{son2021srwarp} and Lee et
al.~\cite{lee2022learning} adapt the resampling to the local
transformation with trained networks. We instead derive the frequency
weighting from the deformation without training and use it to blend
warped and generated detail in an undecimated
pyramid~\cite{starck2007undecimated}, following classical
multiresolution blending~\cite{burt1983laplacian,burt1983multiresolution}.

\providecommand{\TODO}[1]{\textbf{[TODO: #1]}}
\providecommand{\MM}[1]{\textbf{[MM: #1]}}

\section{Method}
\label{sec:method}
\methodfigure
\subsection{Problem Formulation and Overview}
\label{subsec:method_overview}
Given a source portrait $I_s\in[0,1]^{H\times W\times 3}$ and an
anatomical edit preset (\cref{subsec:geometry_layers}), we produce an
edited portrait $I_o$ that follows the prescribed deformation and
retains source-specific appearance. The preset specifies how the
facial control points move and defines an editable region $R$ on the
target image grid. We require $I_o(q)=I_s(q)$ for every pixel
$q\notin R$; within $R$, the deformation determines which details the
source still supports and where to introduce generated detail.

The method has five stages (\cref{fig:method}). We transfer the
preset to the portrait, fit a dense warp, and composite the moving
facial foreground over the stationary background, giving a warped
source anchor $I_w$ and per-pixel colour bounds
(\cref{subsec:geometry_layers}). A visibility-aware measurement operator
$A$ predicts each retained source-pixel colour as the average of the
edited image over that pixel's deformed footprint
(\cref{subsec:measurementmodel}). Its frequency response and coverage
yield a blend weight per pixel and frequency band and a spatial
map (\cref{subsec:spectral_admission}). While we sample a frozen
flow-matching model, this map controls when each latent location is
released from the anchor, and each iteration fits the predicted clean
image to the source measurements (\cref{subsec:diffusion_sampling}).
Finally, we blend the warped and generated images with the band
weights and apply the fit once more to obtain $I_o$
(\cref{subsec:final_reconstruction}). Additional details are provided
in the supplementary material.

\subsection{Anatomy-Guided Deformation and Layer Construction}
\label{subsec:geometry_layers}

\noindent\textbf{Anatomy-guided displacement fields.}
We define reusable edit presets as anatomical control locations in
the canonical UV space of FLAME~\cite{10.1145/3130800.3130813}. For a
source image $I_s$, the dense correspondences of
RealDenseFace~\cite{li2026realdenseface} map each visible UV control
$u_j$ to its image position $p_j$, where we prescribe the
displacement $\Delta p_j=\mu\,w_j\,\mathbf{d}_j$, with $\mu$ the
overall edit magnitude, $w_j$ the local displacement weight, and
$\mathbf{d}_j\in\mathbb{R}^2$ the displacement direction in the source
image. Controls with $\Delta p_j=\mathbf{0}$ around protected facial
features limit deformation there.

A regularised thin-plate spline
(TPS)~\cite{bookstein1989principal} fitted to all control pairs
$(p_j,\Delta p_j)$ gives a dense displacement field $F$. The facial
foreground follows the forward map $\phi(p)=p+F(p)$ and the stationary
background the identity map. Numerically inverting $\phi$ gives, for
each target pixel $q$ in the set $\mathcal D_\psi$ with a valid
foreground correspondence, the source position $\psi(q)$ with
$\phi(\psi(q))=q$. The editable region $R$ defined by the preset
excludes the protected facial features.

\noindent\textbf{Layered scene construction.}
Deformation can expose background that was hidden in the source, so
we separate a deformable facial foreground from a stationary
background. SAM~3~\cite{carion2026sam} gives the source foreground
mask $\alpha_s\in[0,1]^{H\times W}$, and Telea
inpainting~\cite{telea2004image} fills the background beneath it,
producing a complete background image
$I_c\in[0,1]^{H\times W\times 3}$ that retains the observed
background colours. The target foreground mask
$\alpha_t\in[0,1]^{H\times W}$ is $\alpha_s$ bilinearly resampled at
$\psi(q)$, and is zero where the warped surface is occluded or
$q\notin\mathcal D_\psi$. Where
$\alpha_t(q)=0$, the stationary background supplies the target
colour; fractional values blend the two layers at their boundary.

\noindent\textbf{Layer-aware warping and composition constraints.}
We work in linear light: $X_s=\mathcal L(I_s)$ and
$X_c=\mathcal L(I_c)$, where $\mathcal L$ applies the standard sRGB
transfer function per channel. Inside $R$, we resample the source
foreground at $\psi(q)$ with premultiplied
alpha~\cite{porter1984compositing} and composite it over $X_c$ using
$\alpha_t$; outside $R$, we copy the source colours. Converting the
result back to sRGB gives the \emph{warped source anchor} $I_w$.

The same composition bounds the reconstruction. For $q\in R$, the
composite $\alpha_t(q)f+(1-\alpha_t(q))X_c(q)$ of any foreground
colour $f\in[0,1]^3$ lies, per channel, between
\begin{equation}
\label{eq:compositionbounds}
\begin{aligned}
x^{\mathrm{lo}}(q) &= (1-\alpha_t(q))\,X_c(q),\\
x^{\mathrm{hi}}(q) &= x^{\mathrm{lo}}(q)+\alpha_t(q)\,\mathbf{1}_3,
\end{aligned}
\end{equation}
where $\mathbf{1}_3=(1,1,1)^\top$. Outside $R$, we set
$x^{\mathrm{lo}}(q)=x^{\mathrm{hi}}(q)=X_s(q)$. Enforcing
$x^{\mathrm{lo}}\leq x\leq x^{\mathrm{hi}}$ componentwise therefore
fixes the source colours outside the edit, fixes the stationary
background wherever $\alpha_t=0$ inside the edit, and limits colour
changes at partially transparent boundaries.

\subsection{Visibility-Aware Measurement Model}
\label{subsec:measurementmodel}

A facial edit changes the area covered by each source pixel and can
occlude previously visible surfaces. We therefore predict the colour
of each source pixel from the edited image and retain as measurements
the predictions whose footprints remain in the same visible layer.

\noindent\textbf{Visibility-aware measurement operator.}
Following pixel-area observation models in multi-frame
super-resolution~\cite{baker2002limits,elad1997restoration} and
footprint filtering in texture mapping~\cite{heckbert1989fundamentals},
we model a source pixel colour as the average of the edited image over
the pixel's deformed footprint. Let $p$ be a source pixel centre. For
the facial foreground, the forward map $\phi$ has Jacobian
$J(p)=\mathbf I_2+\nabla F(p)$, with $\mathbf I_2$ the $2\times2$
identity matrix; for the observed stationary background, $\phi(p)=p$
and $J(p)=\mathbf I_2$. With $\Xi=[-\tfrac12,\tfrac12]^2$ the unit
square of offsets within the pixel, the local affine approximation
$\phi(p+\xi)\approx\phi(p)+J(p)\xi$ maps the pixel to its
\emph{deformed footprint} $\{\phi(p)+J(p)\xi : \xi\in\Xi\}$.

Let $x(q)\in\mathbb{R}^3$ be the linear-light colour at the centre of
target pixel $q$. The measurement operator $A$ predicts the colour of
source pixel $p$ as
\begin{equation}
\label{eq:footprint-observation}
(Ax)_p =
\int_{\Xi}
\sum_{q} x(q)\,
\Lambda\!\left(\phi(p)+J(p)\xi-q\right)
\,\mathrm{d}\xi ,
\end{equation}
where the bilinear kernel $\Lambda$ interpolates the target image at
each mapped location and the integral averages over the pixel.
Approximating the integral by quadrature gives
$(Ax)_p=\sum_q A_{pq}x(q)$, with $A_{pq}$ the contribution of target
pixel $q$ to the measurement at $p$. Although diffusion operates on
an enlarged crop (\cref{subsec:diffusion_sampling}), we resample each
decoded estimate onto the original image grid before applying $A$, so
$p$ and $q$ both index pixels at the original resolution.

\noindent\textbf{Visibility-aware measurement selection.}
A source colour is a valid measurement only while its surface remains
visible after deformation. We retain $p$ if its deformed footprint
lies entirely within the target image, the local map preserves
orientation ($\det J(p)>0$), and $p$ and every target pixel
contributing to its footprint belong to the same layer, foreground or
background, with no mixed pixel under $\alpha_s$ or $\alpha_t$. Let $\mathcal V$ be the retained
source pixels, $M=|\mathcal V|$, and $N=HW$. Their footprint rows
form $A\in\mathbb R^{M\times N}$, applied independently to each
colour channel, and $y=X_s|_{\mathcal V}\in\mathbb R^{M\times3}$
collects the observed linear-light colours in the same row order.

\noindent\textbf{Source-guided image fitting.}
Following the data-fidelity subproblem of
DiffPIR~\cite{zhu2023denoising}, we fit an image that stays close to a
linear-light candidate $\widehat x\in\mathbb R^{N\times 3}$ while its
footprint averages agree with $y$, subject to the bounds of
\cref{eq:compositionbounds}:
\begin{equation}
\label{eq:bounded_fitting}
\mathcal P(\widehat x)
=
\arg\min_{x^{\mathrm{lo}}\leq x\leq x^{\mathrm{hi}}}
\frac{1}{2}\lVert x-\widehat x\rVert_F^2
+
\frac{\rho^2}{2\sigma^2}\lVert Ax-y\rVert_F^2 ,
\end{equation}
where $\sigma$ is the measurement uncertainty, shared by all retained
pixels, $\rho$ the tolerable deviation from the candidate, and
$\rho^2/\sigma^2$ weights measurement agreement against fidelity to
$\widehat x$. We approximate the minimiser with accelerated
projected-gradient optimisation~\cite{beck2009fista}. Since each
measurement constrains only a footprint average, different fine-scale
patterns can produce similar predicted source colours; we next
analyse the frequency response of $A$ to estimate which details are
weakly constrained.

\subsection{Operator-Guided Spectral Admission}
\label{subsec:spectral_admission}

\noindent\textbf{Operator-derived spectral evidence.}
We evaluate the response of each retained measurement to a
unit-amplitude sinusoid on the target image grid. For a spatial
frequency $k=(k_x,k_y)^\top$ in cycles per target pixel, the response
of measurement $p\in\mathcal V$ is
\begin{equation}
\label{eq:frequency_response}
h_p(k)=\sum_q A_{pq}
\exp\!\left(2\pi\mathrm{i}\,k^\top(q-\phi(p))\right),
\end{equation}
where $q$ indexes the target pixel centres and $\phi(p)$ sets the
phase origin at the centre of the deformed footprint. The magnitude
$|h_p(k)|$ is the fraction of the sinusoid's amplitude that survives
the footprint average. We distribute each squared response
$|h_p(k)|^2$ to the target pixels in its footprint using the weights
$A_{pq}$, and define the local evidence $e(q,k)$ and the
\emph{admission score} $r(q,k)$ as
\begin{equation}
\label{eq:spectral_evidence}
\begin{aligned}
e(q,k) &= \frac{1}{\sigma^2}
          \sum_{p\in\mathcal V} A_{pq}\,|h_p(k)|^2,\\
r(q,k) &= \frac{1}{1+\rho^2 e(q,k)}.
\end{aligned}
\end{equation}
The reciprocal form mirrors the gain with which the quadratic fit in
\cref{eq:bounded_fitting} transmits a change in the candidate image: strongly measured frequencies are
attenuated, and weakly measured ones pass. If no measurement covers
$q$, then $e(q,k)=0$ and $r(q,k)=1$.

\noindent\textbf{Multiscale spectral admission.}
For the final composition, we compute one \emph{admission map} per
band of an undecimated binomial
pyramid~\cite{burt1983laplacian,starck2007undecimated} with $K=5$
detail bands $B_l(I)$, indexed $l=0,\ldots,K-1$ from fine to coarse,
and a low-frequency residual $B_K(I)$, all at the spatial resolution
of the input image. With $\Theta_l(k)$ the frequency response of the
operator that extracts band $l$ and $\mathcal S_l$ the set of
frequencies sampled for it, the map averages the admission score over
the band,
\begin{equation}
\label{eq:band_admission}
a_l(q) = \sum_{k\in\mathcal S_l} \omega_l(k)\,r(q,k),
\end{equation}
with weights $\omega_l(k)\propto|\Theta_l(k)|^2$ normalised to sum to
one over $\mathcal S_l$. A higher value favours the generated band at
$q$, a lower value the corresponding band of the warped source
anchor.

\noindent\textbf{Spatial generation freedom.}
For diffusion sampling, we combine the admission maps with the source
coverage $\kappa(q)=\sum_{p\in\mathcal V} A_{pq}$, the total weight
that a target pixel receives from the retained measurements, which
can fall below one where local enlargement spreads the measurements
over a larger target area. We define the \emph{spatial generation
freedom} as
\begin{equation}
\label{eq:spatial_freedom}
n(q)=\max\!\left\{1-\min\{1,\kappa(q)\},\,\max_{0\leq l\leq K}a_l(q)\right\}.
\end{equation}
The first term is the coverage deficit, with coverage clipped at one;
the second admits generation where a footprint covers the target but
attenuates detail in some band.

We restrict both maps to the requested facial edit using the target
foreground mask $\alpha_t$ and a boundary taper $\eta(q)$, which
decreases from one to zero over the final four pixels approaching the
boundary of $R$ and vanishes outside $R$:
\begin{align}
\label{eq:gated_admission}
\widetilde a_l(q) &= a_l(q)\,\alpha_t(q)\,\eta(q),\\
\label{eq:gated_freedom}
\widetilde n(q) &= n(q)\,\alpha_t(q)\,\eta(q).
\end{align}
We use $\widetilde n$ to control diffusion sampling and
$\widetilde a_l$ to blend the generated and warped images in band $l$.

\subsection{Measurement-Guided Diffusion Sampling}
\label{subsec:diffusion_sampling}

A frozen flow-matching model synthesises the detail that
$\widetilde n$ admits, with four updates (a)--(d) per sampling
iteration.

\noindent\textbf{Latent initialisation.}
Let $E$ and $D$ denote the latent encoder and decoder of FLUX.1 Kontext [dev]~\cite{labs2025flux, liu2022flow, rombach2022high}.
We sample on a crop around $R$, with $\mathcal G_{\mathrm c}$
resampling from the original image grid to the crop and
$\mathcal G_{\mathrm o}$ from the crop back to the original grid. We
encode the warped source anchor as
$z_w=E(\mathcal G_{\mathrm c}(I_w))$. Following the spatially varying
sampling strengths of Differential
Diffusion~\cite{levin2025differential}, we set the per-pixel strength
$s(q)=\widetilde n(q)$ (\cref{eq:gated_freedom}), resample it to the
crop, and average-pool it to the latent grid to obtain $s_z$.

The model follows the linear interpolation path
$(1-\tau)\,z_{\mathrm{clean}}+\tau\,z_{\mathrm{noise}}$, with $\tau=0$
the clean and $\tau=1$ the noise endpoint, over $N_\tau$ iterations
with noise levels $1=\tau_0>\tau_1>\cdots>\tau_{N_\tau}=0$. We draw
$\epsilon\sim\mathcal N(0,\mathbf I)$ once and set the first iterate
to $z_i=\epsilon$ for $i=0$. Following the known-region conditioning
principle of RePaint~\cite{lugmayr2022repaint} and Blended Latent
Diffusion~\cite{avrahami2023blended}, locations that remain anchored
are reset to the \emph{anchor latent}, which at noise level $\tau$ is
\begin{equation}
\label{eq:anchor_latent}
z_w^{(\tau)}=(1-\tau)z_w+\tau\epsilon .
\end{equation}

\noindent\textbf{(a) Predict the clean latent.}
The frozen model predicts a velocity from the current latent $z_i$,
the noise level $\tau_i$, and the text condition $c_{\mathrm{text}}$;
extrapolating to each endpoint of the interpolation path gives
\begin{equation}
\label{eq:clean_prediction}
\begin{aligned}
v_i &= v_\theta(z_i,\tau_i,c_{\mathrm{text}}),\\
\widehat z_{0,i} &= z_i-\tau_i v_i,\\
\widehat\epsilon_i &= z_i+(1-\tau_i)v_i.
\end{aligned}
\end{equation}
The estimate $\widehat\epsilon_i$ is recomputed at every iteration and
used in (c), whereas the anchor in \cref{eq:spatial_anchoring} reuses
the fixed draw $\epsilon$.

\noindent\textbf{(b) Fit the predicted image to the source.}
We decode the predicted clean latent, resample it to the original
image grid, and convert it to linear light,
$\widehat x_{0,i}=\mathcal L(\mathcal G_{\mathrm o}(D(\widehat z_{0,i})))$,
then apply the bounded fit of \cref{eq:bounded_fitting},
\begin{equation}
\label{eq:sampling_correction}
\bar x_{0,i}=\mathcal P(\widehat x_{0,i}),
\end{equation}
with $A$, $y$, and the bounds $x^{\mathrm{lo}},x^{\mathrm{hi}}$ fixed
throughout sampling. Mapping the result back to the crop and encoding
it gives the fitted clean latent
$\bar z_{0,i}=E(\mathcal G_{\mathrm c}(\mathcal L^{-1}(\bar x_{0,i})))$.

\noindent\textbf{(c) Correct the latent.}
Following the decomposition into clean and noise endpoints used in
FlowDPS~\cite{kim2025flowdps}, we retain the predicted noise endpoint
$\widehat\epsilon_i$ and replace the predicted clean endpoint
$\widehat z_{0,i}$ with the fitted latent $\bar z_{0,i}$.
Interpolating these endpoints at the next noise level $\tau_{i+1}$
gives the ordinary Euler update plus a correction:
\begin{equation}
\label{eq:corrected_latent}
\begin{aligned}
z_{i+1}^{\mathrm{Euler}}
&= z_i + (\tau_{i+1}-\tau_i)v_i,\\
z_{i+1}^{\mathrm{corr}}
&= z_{i+1}^{\mathrm{Euler}}
 + (1-\tau_{i+1})(\bar z_{0,i}-\widehat z_{0,i}),
\end{aligned}
\end{equation}
where the factor $1-\tau_{i+1}$ is the interpolation weight of the
clean endpoint.

\noindent\textbf{(d) Re-anchor unreleased locations.}
Comparing the strength map $s_z$ with the next noise level
$\tau_{i+1}$ gives an elementwise release mask $m_i$. Released
locations take the corrected update of \cref{eq:corrected_latent},
and the rest are reset to the anchor latent of
\cref{eq:anchor_latent} at the same noise level:
\begin{align}
\label{eq:latent_release}
m_i &= \mathbf{1}\!\left[s_z>\tau_{i+1}\right],\\
\label{eq:spatial_anchoring}
z_{i+1}
&= m_i\odot z_{i+1}^{\mathrm{corr}}
+ (1-m_i)\odot z_w^{(\tau_{i+1})}.
\end{align}
Locations with larger $s_z$ are thus released earlier, and those with
$s_z=0$ stay anchored throughout sampling. Decoding the final latent
and resampling it to the original image grid gives the generated
image $I_g=\mathcal G_{\mathrm o}(D(z_{N_\tau}))$.

\mainqualitativefigure

\subsection{Frequency-Selective Composition and Final Reconstruction}
\label{subsec:final_reconstruction}

The generated image $I_g$ may alter fine texture even where the warped
source anchor $I_w$ retains reliable detail. We therefore blend the
two at each spatial scale and fit the composite to the source
measurements.

\noindent\textbf{Frequency-selective composition.}
Following multiresolution blending~\cite{burt1983multiresolution},
we decompose $I_w$ and $I_g$ on the target image grid into the
pyramid bands $B_l$ of \cref{subsec:spectral_admission}, computed in
sRGB, and blend them with the gated
maps $\widetilde a_l$ of \cref{eq:gated_admission}:
\begin{equation}
\label{eq:spectral_composition}
I_{\mathrm{mix}}=\operatorname{clip}_{[0,1]}\!\left(
\sum_{l=0}^{K}
\left[
(1-\widetilde a_l)\odot B_l(I_w)
+\widetilde a_l\odot B_l(I_g)
\right]\right).
\end{equation}
Where all gated weights vanish, the anchor bands sum to $I_w$.

\noindent\textbf{Final source-guided reconstruction.}
Composition can change the footprint averages predicted by $A$, and
clipping to $[0,1]$ alone does not enforce the layer-specific bounds.
We therefore use the linear-light composite
$\mathcal L(I_{\mathrm{mix}})$ as the candidate in the bounded fit of
\cref{eq:bounded_fitting} and convert the result back to sRGB:
\begin{equation}
\label{eq:final_reconstruction}
I_o=\mathcal L^{-1}\!\left[
\mathcal P\bigl(\mathcal L(I_{\mathrm{mix}})\bigr)
\right].
\end{equation}
Since \cref{eq:compositionbounds} fixes
$x^{\mathrm{lo}}(q)=x^{\mathrm{hi}}(q)=X_s(q)$ outside $R$, this
yields $I_o(q)=I_s(q)$ there on the original image grid.

\section{Experiments}
\label{sec:experiments} 
\mainresultstable

\subsection{Experimental Setting}
\label{sec:experimental_setting}

\noindent \textbf{Implementation Details.}
We use FLUX.1 Kontext [dev]~\cite{labs2025flux} as a frozen flow-matching model without fine-tuning, with 20 Euler sampling steps. All input images are resized to a maximum dimension of $1024$ pixels. To improve fine-detail synthesis, we extract a window that encloses the edited facial region and enlarge it by $3\times$ ($2\times$ for the largest windows) before diffusion sampling. For a fair comparison, the crop-based baselines receive the same window, resized to the native resolution of their backbone. They thus see the edited region at a comparable or higher magnification than our method. On a single NVIDIA RTX A6000 GPU, the method takes $75$ secs per edit, excluding preprocessing.

\noindent\textbf{Datasets.}
We build an evaluation set from four facial image datasets: a self-collected
dataset, London Face Dataset~\cite{DeBruine2017}, FFHQ~\cite{karras2019style},
and LPFF~\cite{Wu_2023_ICCV}. From a pool of 360 images (180 frontal, 180 profile), we evaluate 12 edit types: six frontal and six profile, all listed in the supplementary material. 

\noindent\textbf{Metrics.}
As paired ground truth is unavailable for precise facial edits, we evaluate geometric accuracy against the prescribed deformation and appearance preservation against the source image. We report mean results across evaluation cases and include the exact geometric warp as an unranked reference. \textbf{(1) Geometric Accuracy.}
We report the \emph{Displacement Ratio} (DR); \emph{Contour Error} (CE), the median distance to the target contour in pixels; and \emph{Contour Accuracy} (CA@1px), the percentage of contour points within one pixel of their target positions. We additionally report DragBench Mean Distance (MD)~\cite{shi2024dragdiffusion}, Warp Error (WE)~\cite{zhu2025training}, and optical-flow-based displacement recovery (Flow rec.)~\cite{kroeger2016fast,geng2024motion}. \textbf{(2) Appearance and Identity Preservation.} We measure changes outside the edit region using LPIPS~\cite{zhang2018unreasonable} and optical-flow displacement (Shift). We assess identity preservation using ArcFace~\cite{deng2019arcface} similarity. \textbf{(3) Detail Fidelity.} We measure texture preservation within the edited region using LPIPS$_{\text{edit}}$ and \emph{Detail}, defined as high-frequency SSIM~\cite{wang2004ssim}, both compared against the exact geometric warp. Since these metrics measure texture preservation rather than perceptual quality, we separately evaluate visual preference through a user study. The exact definitions are provided in the supplementary material.

\noindent \textbf{Baselines.}
We compare against 13 image-editing baselines grouped into five categories by the conditioning they receive (\cref{tab:main_results}). All methods are evaluated on identical source images and intended edits. Conditioning protocols and implementation settings are provided in the supplementary material.

\subsection{Comparison with Other Methods}
\ablationfigure

As shown in \cref{tab:main_results}, \methodname\;achieves the best result in five of the six edit accuracy metrics, reducing the Contour Error from $1.05$\,px to $0.40$\,px and increasing the Contour Accuracy from $67.2\%$ to $85.3\%$ relative to the best baseline. Instruction-based editors and Motion Guidance show the largest contour errors and shift content outside the edit region; drag-based methods reach only part of the prescribed displacement (low DR); and the inverse-problem solvers, although the most accurate baselines, remain above one pixel. DragDiffusion and FreeFine are slightly better only on MD, whose feature matching cannot resolve few-pixel displacements. Our method also best preserves identity and source detail: relative to Inpaint4Drag, \emph{Detail} increases from $0.81$ to $0.97$ and LPIPS$_{\text{edit}}$ drops from $0.052$ to $0.018$.

\cref{fig:qualitative_results} confirms these results. The simple warp reaches the target contour, but blurs stretched texture, e.g., the beard along the widened jaw. DragDiffusion misses the target contour, FreeFine comes closer but blurs fine texture, Inpaint4Drag leaves seams and colour shifts (cheek, second row), and FlowDPS introduces artefacts such as ghosting around the reduced chin. Our method reaches the target in all three cases while preserving facial hair and skin texture. Comparisons with all baselines are made in the supplementary material.

\noindent \textbf{User Study.}
To further validate our results, $31$ volunteers chose, in A/B trials showing the original photo, two results and the target contour, the result whose outline is closer to the target (edit accuracy) and the one that looks more realistic. Our method is preferred in $78.6\%$ of the $775$ judgments for edit accuracy and in $77.7\%$ for realism, and over every baseline on both questions (\cref{tab:user_study}, all $p<0.001$), including Inpaint4Drag ($76.4\%$ and $78.9\%$). Details are given in the supplementary material.

\userstudytable

\subsection{Ablation Study}
We ablate the five main components of our method on the London Face Dataset~\cite{DeBruine2017} ($60$ frontal and $60$ profile images), disabling one at a time (\cref{tab:main_ablations,fig:ablationfigure}). Removing the measurement model almost triples the contour error and causes streaking in the advanced chin. Using the generated output directly instead of the final composition and fit loses the source detail (\emph{Detail} $0.977\to0.877$), and dropping the layered scene causes errors where the chin and jaw meet the background. Spectral admission and measurement-guided sampling change the mean metrics less, but without them the beard texture is lost, or the synthesised details no longer agree with the source (\cref{fig:ablationfigure}). Each variant is detailed in the supplementary material.

\section{Limitations and Future Work}
Our method relies on off-the-shelf estimators for the dense facial correspondences~\cite{li2026realdenseface} and the foreground mask~\cite{carion2026sam}, whose errors propagate to the deformation, and it fills revealed background with classical inpainting~\cite{telea2004image}, which cannot synthesise complex textures. Future work could add a generative background prior or a 3D deformation that also updates the shading.

\mainablations

\section{Conclusion}
\label{sec:discussion}
We have presented \methodname, a training-free method that formulates fine-grained geometric facial editing as an inverse problem under a prescribed deformation. A visibility-aware measurement model and its frequency response determine where and at which spatial scales the source still constrains the result, guiding both flow-matching sampling and the composition of warped and generated detail. Experiments and a user study show that \methodname\;follows the target contour more accurately than existing methods while better preserving identity and fine source detail.

\clearpage

{
    \small
    \bibliographystyle{ieeenat_fullname}
    \bibliography{main}
}

\setcounter{page}{1}
\maketitlesupplementary
\appendix

\renewcommand{\thetable}{S\arabic{table}}
\renewcommand{\thefigure}{S\arabic{figure}}
\renewcommand{\theequation}{S\arabic{equation}}

\setcounter{table}{0}
\setcounter{figure}{0}
\setcounter{equation}{0}

\providecommand{\TODO}[1]{\textbf{[TODO: #1]}}
\providecommand{\MM}[1]{\textbf{[MM: #1]}}

\section*{Table of Contents}
\begin{itemize}

    \item \textbf{Appendix \ref{sec:supp_presets}}:
    Anatomical Edit Presets

    \item \textbf{Appendix \ref{sec:supp_experimental}}:
    Additional Experimental Details

    \item \textbf{Appendix \ref{sec:supp_ablations}}:
    Additional Ablation Studies

    \item \textbf{Appendix \ref{sec:supp_qualitative}}:
    Additional Qualitative Results

    \item \textbf{Appendix \ref{sec:supp_user_study}}:
    User Study Details

    \item \textbf{Appendix \ref{sec:supp_limitations}}:
    Limitations and Failure Cases
\end{itemize}

\section{Anatomical Edit Presets}
\label{sec:supp_presets}

We define reusable anatomical edit presets on the canonical FLAME template~\cite{10.1145/3130800.3130813}, allowing the same edit specification to be applied across different subjects and facial orientations. Each preset comprises (i) anatomical anchors specified by FLAME vertex indices, (ii) a canonical displacement profile defined in FLAME UV space, and (iii) displacement magnitudes, directions, and protection constraints governing its transfer to the source image. Since FLAME provides a fixed mesh topology and UV parameterisation, the anatomical anchors and canonical displacement profiles are subject-independent. Their transfer to individual portraits relies on dense facial correspondences from RealDenseFace~\cite{li2026realdenseface} and segmentation masks from SAM~3~\cite{carion2026sam}.

\begin{figure*}[t]
    \centering
    \includegraphics[width=\textwidth]{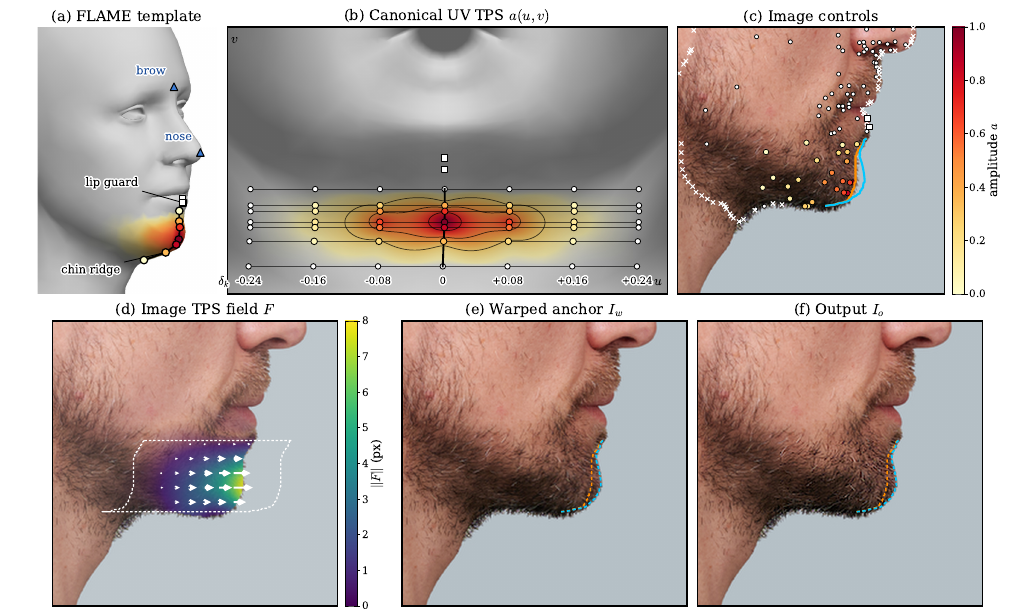}
    \caption{\textbf{Chin-advancement preset, from FLAME to the image.}
    (a)~FLAME template with the preset anchors: the seven chin-ridge
    vertices (circles, coloured by the ridge amplitude $r_i$), the
    lower-lip guard vertices (squares), and the nose and brow vertices
    that set the facing direction (triangles). The surface colour is the
    canonical amplitude $a$ at each vertex.
    (b)~The $7\times7$ UV controls $c_{ik}$ (hollow: zero value) on the
    FLAME UV layout, shaded with the template relief, and the fitted
    amplitude $a(u,v)$ with contours at $0.25$, $0.5$ and $0.75$. The
    labels give the transverse offsets $\delta_k$.
    (c)~Controls in the source image: moving vertex controls coloured by
    $w_j$, zero-displacement vertex controls (white dots), fixed outline
    controls (crosses), lip guards (squares), and the SAM chin outline
    (orange) with its target (cyan).
    (d)~Image TPS field $F$ on the face layer, arrows at $2.5\times$
    length, and the edit region $R$ (dashed).
    (e)~Warped source anchor $I_w$ and (f)~output $I_o$, with the source
    outline (orange) and the outline reached by the image TPS (cyan).}
    \label{fig:supp_preset_pipeline}
\end{figure*}

In \cref{fig:supp_preset_pipeline}, we illustrate the complete preset construction and transfer pipeline using the chin advancement example from Fig.~2 of the main paper. We further provide the configurations of five representative anatomical presets in \cref{tab:supp_presets}: cheek reduction, jaw widening, chin widening, chin advancement, and chin reduction, covering the edits presented in the main paper and user study.

\subsection{Anatomical Anchors}
\label{subsec:supp_preset_anchors}

Chin advancement is anchored on seven FLAME vertices along the facial
midline, from below the lower lip to beneath the chin
(\cref{fig:supp_preset_pipeline}a). Two lower-lip vertices act as
guards that must stay fixed, and the nose-tip and brow vertices
determine the direction in which the face points in the image. Each
vertex $j$ has a fixed coordinate $u_j\in[0,1]^2$ in the FLAME UV
layout, so the anchors require no fit of a FLAME shape to the subject.

\subsection{Preset Parameters}
\label{subsec:supp_preset_file}

Chin advancement and chin reduction share one preset file and differ
only in the sign of the displacement. Besides the anchors, the file
holds the canonical profile and the parameters of the image stage. The
profile consists of seven ridge amplitudes
$r=(0,0.4,0.7,1,0.85,0.35,0)$, ordered from the lip to the neck, and
seven transverse amplitudes $t=(0,0.15,0.65,1,0.65,0.15,0)$ at the UV
offsets $\delta=(-0.24,-0.16,-0.08,0,0.08,0.16,0.24)$. The image stage
uses a search radius of $40$\,px for the chin outline, smoothing
weights of $10^{-6}$ for the UV spline and $512$\,px$^2$ for the image
spline, and a default magnitude of $\mu=8$\,px, with an upper limit of
$24$\,px above which the preset is rejected.

\subsection{Canonical UV Thin-Plate Spline}
\label{subsec:supp_preset_uv}

Let $\bar u_1,\ldots,\bar u_7$ denote the UV coordinates of the ridge
vertices, $r_i$ the ridge amplitudes, and $\delta_k$ and $t_k$ the
transverse offsets and amplitudes, $k=1,\ldots,7$. The preset places
the $49$ UV controls
\begin{equation}
\label{eq:supp_uv_controls}
c_{ik}=\bar u_i+(\delta_k,0)^\top,\qquad s_{ik}=r_i\,t_k ,
\end{equation}
on seven rows across the chin (\cref{fig:supp_preset_pipeline}b). The
first and last rows and the outermost columns have zero value. We fit
a scalar TPS to the pairs $(c_{ik},s_{ik})$ with smoothing weight
$\lambda_{\mathrm{uv}}=10^{-6}$,
\begin{equation}
\label{eq:tps-displacement}
\tilde a(u,v)=
\sum_{i,k}\beta_{ik}\,
U(\lVert (u,v)^\top-c_{ik}\rVert_2)
+T^\top[1,u,v]^\top ,
\end{equation}
where $U(r)=r^2\log r$ is the TPS radial basis function,
$\beta_{ik}\in\mathbb{R}$ are the fitted radial weights, and
$T\in\mathbb{R}^{3}$ contains the affine coefficients. To suppress
extrapolation beyond the
chin, we clip $\tilde a$ to $[0,1]$, multiply it by linear fades that
reach zero at the first and last ridge rows (over $0.006$ in $v$) and
at the outermost columns (over $0.015$ in $u$), divide by the maximum
of $\tilde a$ along the ridge, and clip to $[0,1]$ again. The result is
a compact amplitude $a:[0,1]^2\to[0,1]$ that peaks at the chin
prominence and decays towards the lip, the neck and the cheeks. It is
non-zero on $101$ of the $5023$ FLAME vertices
(\cref{fig:supp_preset_pipeline}a). The amplitude is a weight, not an
edited UV coordinate: the preset deforms neither the UV atlas nor a
mesh, and $a$ is computed once per preset.

\subsection{Transfer to the Image}
\label{subsec:supp_preset_image}

\noindent\textbf{Vertex controls.}
For each cell of a $512\times512$ UV grid, RealDenseFace predicts the
image position of the corresponding surface point. Bilinear
interpolation of this grid at $u_j$ gives the image position
$p_j=\mathcal C_{I_s}(u_j)$ of every FLAME vertex. With
$x_{\mathrm{nose}}$ and $x_{\mathrm{brow}}$ the horizontal image
coordinates of the nose and brow vertices, the facing direction is
$s=\operatorname{sign}(x_{\mathrm{nose}}-x_{\mathrm{brow}})$; the preset
rejects images with $|x_{\mathrm{nose}}-x_{\mathrm{brow}}|<10$\,px,
which are not profiles. The displacement of
$p_j$ becomes
\begin{equation}
\label{eq:supp_chin_displacement}
\Delta p_j=\mu\,w_j\,\mathbf d,\qquad w_j=a(u_j),\qquad
\mathbf d=(\pm s,0)^\top ,
\end{equation}
with the plus sign for advancement, the minus sign for reduction, and
$\mu=8$\,px at the evaluation resolution. A vertex is retained if its
image position lies inside the image and on the SAM face mask, and if
it belongs to the visible half of the face. Since a profile shows one
side of the face, we take as visible the template half whose
lower-cheek vertices project farther behind the chin ridge. Every
second retained vertex with $w_j>0.01$ becomes a moving control, and
every seventh retained vertex with $w_j=0$ a zero-displacement
control.

\supppresettransfer

\noindent\textbf{Outline controls.}
The visible chin outline is a view-dependent silhouette and rarely
passes through FLAME vertices, so we add controls on the observed
outline. For each image row spanned by the projected ridge, we take
the outermost SAM face pixel in the facing direction within $40$\,px
of the ridge, and smooth the resulting curve with a five-row median
filter (orange in \cref{fig:supp_preset_pipeline}c). Each outline
point obtains a UV coordinate by interpolating the ridge UVs along the
image row, and the displacement $\mu\,a\,\mathbf d$ at that coordinate,
which is set to zero at both ends of the outline. The displaced points
form the target outline (cyan). Every second outline point becomes a
control.

\noindent\textbf{Guards and fit.}
Zero-displacement controls hold the rest of the image: every eighth
pixel of the face outline away from the chin, the two end points of
the chin outline, the two lower-lip vertices, and $40$ points on the
image border. Controls that fall into the same half-pixel cell are
merged by averaging, which leaves $578$ controls for the portrait of
\cref{fig:supp_preset_pipeline}. The image TPS of
\cref{eq:tps-displacement} is fitted to these controls with smoothing
weight $512$\,px$^2$ and evaluated on the full image grid
(\cref{fig:supp_preset_pipeline}d). The preset is rejected if
$\det(\mathbf I_2+\nabla F)\leq 0$ anywhere on the face; for this
portrait, the minimum is $0.93$. The inverse map $\psi$ follows by
solving $\phi(p)=q$ for each target pixel $q$ with Newton's method
and the analytic TPS Jacobian (at most $10$ iterations).

\noindent\textbf{Edit region.}
The editable region $R$ spans the image rows between the end points of
the chin outline, from $90$\,px inside the source outline to
$\mu+24$\,px outside it. We exclude all rows down to $8$\,px below
the lower-lip vertices, as well as the SAM hair, neck and clothing
masks (dashed in \cref{fig:supp_preset_pipeline}d).

\noindent\textbf{Warped source anchor.}
Throughout, $\operatorname{bilinear}(f,p)=\sum_q f(q)\,\Lambda(p-q)$
denotes bilinear interpolation of an image $f$ at a continuous
position $p$, where the sum runs over pixel centres $q$ and
$\Lambda(t)=\max(0,1-|t_x|)\max(0,1-|t_y|)$ is the bilinear kernel.
Following
premultiplied-alpha compositing~\cite{porter1984compositing}, we
interpolate the mask-weighted source colours and the source mask at
the same location. Dividing the former by the latter gives the warped
foreground colour for $q\in\mathcal D_\psi$:
\begin{equation}
\label{eq:warped-foreground}
f_w(q)=
\operatorname{clip}_{[0,1]}\!\left(
\frac{\operatorname{bilinear}(\alpha_s X_s,\psi(q))}
     {\max\!\left(\operatorname{bilinear}(\alpha_s,\psi(q)),\varepsilon\right)}
\right),
\end{equation}
where $\varepsilon>0$ prevents the division by zero, and
$f_w(q)=\mathbf{0}$ outside $\mathcal D_\psi$, where $\alpha_t$ is
zero. Within $R$, we blend the
warped foreground with the stationary background using $\alpha_t$;
outside $R$, we copy the source colours:
\begin{equation}
\label{eq:warped_anchor}
\begin{aligned}
X_w(q) &=
\begin{cases}
\alpha_t(q)f_w(q)+(1-\alpha_t(q))X_c(q), & q\in R,\\
X_s(q), & q\notin R,
\end{cases}\\
I_w &= \mathcal L^{-1}(X_w).
\end{aligned}
\end{equation}
Under enlargement, several target pixels draw on the same source
neighbourhood, which can blur fine texture. The measurement model of
the main paper accounts for this change in sampling
density.

\noindent\textbf{Accuracy of the transfer.}
Both splines are smoothed, so the image TPS approximates rather than
reproduces the target outline. For the portrait of
\cref{fig:supp_preset_pipeline}, the requested peak displacement of
the outline is $8$\,px and the fitted TPS reaches $7.66$\,px. The mean
displacement along the outline is $4.58$\,px against $4.53$\,px
requested, the largest deviation from the target outline is
$1.53$\,px, and the lower-lip guards move by at most $0.06$\,px. Pixels
outside $R$ are copied from the source by the bounds of
Eq. (1) of the main paper, so residual motion there does not change
the output.

\subsection{Reuse Across Subjects}
\label{subsec:supp_preset_transfer}

\cref{fig:supp_preset_transfer} applies the same preset file,
unchanged, to four further portraits from the self-collected and
London datasets, two for chin advancement and two for chin reduction.
Between subjects, only the RealDenseFace prediction and the SAM masks
change, and the reduction only reverses the sign of $\mathbf d$. The
canonical amplitude lands on the chin in every portrait.
\cref{tab:supp_preset_transfer} reports the fit: the peak of the image
TPS reaches $7.49$ to $7.72$\,px of the requested $8$\,px, the largest
outline deviation is at most $1.92$\,px, and the Jacobian determinant
on the face stays positive. It is lower for the reductions, which
compress the chin.

\begin{table}[t]
\centering
\footnotesize
\setlength{\tabcolsep}{3.5pt}
\begin{tabular}{@{}llcccc@{}}
\toprule
Dataset & Edit & Peak (px) & Dev.\ (px) & $\min\det$ & Controls \\
\midrule
Self-collected & advancement & 7.55 & 1.05 & 0.99 & 576 \\
Self-collected & advancement & 7.53 & 0.98 & 0.99 & 588 \\
Self-collected & reduction   & 7.49 & 1.92 & 0.74 & 609 \\
London         & reduction   & 7.72 & 0.48 & 0.82 & 612 \\
\bottomrule
\end{tabular}
\caption{\textbf{Fit of the transferred chin preset} for the
portraits of \cref{fig:supp_preset_transfer}, from left to right.
Peak: largest outline displacement of the image TPS (requested:
$8$\,px). Dev.: largest distance between the outline reached by the
TPS and the target outline. $\min\det$: minimum Jacobian determinant
of the forward map on the face. Controls: image TPS controls after
merging.}
\label{tab:supp_preset_transfer}
\end{table}

\subsection{Presets of the Evaluated Edits}
\label{subsec:supp_preset_library}

\cref{tab:supp_presets} lists the presets of the five edits shown in
the main paper and used in the user study. Chin advancement and chin
reduction share the preset described above. Chin widening and jaw
widening follow the same construction for frontal portraits. Their UV
controls lie at FLAME vertices arranged in five rows of seven across
the chin, or at nine positions along straight UV segments between six
left/right vertex pairs of the jaw. The displacement is horizontal and
points outward on both sides of the face, and its magnitude is a
fraction of the chin or jaw width measured in the image between two
anchor vertices, so the edit scales with the face. Cheek reduction
replaces the UV TPS with a Gaussian falloff in $u$ around two lateral
vertex polylines, and computes the inward displacement along each
polyline from the SAM cheek outline. All five edits share the image
stage: vertex controls transferred through RealDenseFace, outline
controls on the SAM silhouette, zero-displacement guards, a smoothed
image TPS, the Jacobian test, and the Newton inverse.

\begin{table*}[t]
\centering
\footnotesize
\setlength{\tabcolsep}{4pt}
\begin{tabular}{@{}llllll@{}}
\toprule
Edit & View & Anchors (FLAME vertices) & Canonical profile & Displacement & Magnitude $\mu$ (limit) \\
\midrule
Cheek reduction  & F & 2 lateral polylines, 6 each & Gaussian, $\sigma_u=0.065$ & horizontal, inward  & 6.5\% of half-width (12\,px) \\
Jaw widening     & F & 6 left/right vertex pairs   & UV TPS, $6\times9$         & horizontal, outward & 8\% of half jaw width (12\,px) \\
Chin widening    & F & $5\times7$ vertex grid      & UV TPS, $5\times7$         & horizontal, outward & 10\% of half chin width (8\,px) \\
Chin advancement & P & 7-vertex chin ridge         & UV TPS, $7\times7$         & horizontal, $+s$    & 8\,px (24\,px) \\
Chin reduction   & P & 7-vertex chin ridge         & UV TPS, $7\times7$         & horizontal, $-s$    & 8\,px (24\,px) \\
\bottomrule
\end{tabular}
\caption{\textbf{Presets of the five evaluated edits.} View: frontal
(F) or profile (P). Anchors: FLAME vertices referenced by the preset.
Canonical profile: UV TPS with the given grid of controls, or a
Gaussian falloff in $u$ around the anchor polylines. Displacement:
image direction of $\Delta p_j$, with $s$ the facing sign. Magnitude:
default $\mu$ and, in parentheses, the limit above which the preset is
rejected. Chin and jaw widths are measured in the image between anchor
vertices; for cheek reduction, $\mu$ is relative to the distance from
the SAM cheek outline to the facial midline.}
\label{tab:supp_presets}
\end{table*}

\section{Additional Experimental Details}
\label{sec:supp_experimental}

\timebenchmark

\subsection{Implementation Details}
\label{sec:supp_implementation}

\noindent\textbf{Diffusion sampling.}
We use FLUX.1 Kontext [dev]~\cite{labs2025flux} as a frozen flow-matching model without fine-tuning, with $20$ Euler sampling steps, a distilled guidance scale of $2.5$, and the fixed text prompt ``a photograph of a person''. All source images are resized to a maximum dimension of $1024$ pixels while preserving their aspect ratio. To improve fine-detail synthesis, we extract a window enclosing the edited facial region with a $48$\,px margin and enlarge it by $3\times$ ($2\times$ for the largest windows) before diffusion sampling. The decoded image estimates are resampled to the original image grid before applying source-guided fitting. We set the measurement uncertainty to $\sigma=0.02$ uniformly across all valid source measurements and the source-fidelity parameter to $\rho=0.05$. Both parameters are shared between the source-guided fitting objective and the spectral admission formulation (Eqs.~(3) and (5) of the main paper). For comparable spatial resolution, the crop-based baselines receive the same image window, resized to the native resolution of their respective backbones.

\noindent\textbf{Layered scene construction.}
We obtain the source foreground mask using SAM~3~\cite{carion2026sam}, prompted with the text labels ``face'', ``head'', ``person'', ``hair'', ``neck'', and ``shirt''. The foreground comprises the visible facial surface, including the ears, lips, eyes, and eyebrows, obtained by completing the face mask with the corresponding head and adjacent person-mask regions. Hair, neck, and clothing are assigned to the stationary background, except for edits involving neck deformation, such as chin widening, chin downturn, and neck thickening, for which the attached neck region is included in the foreground. The SAM~3 masks are initially binarised. For edits that contract the facial silhouette, we estimate a local edge matte within $3$\,px of the external silhouette. Fractional alpha values arise from this edge matte and from bilinear resampling during deformation.

\noindent\textbf{Measurement operator and visibility selection.}
We approximate the deformed footprint integral using a uniform $4\times4$ quadrature grid and bilinear interpolation. Using the source and target foreground masks $\alpha_s$ and $\alpha_t$, respectively, we assign each source pixel $p$ and contributing target pixel $q$ a layer label. For a mask value $\alpha$, we define the corresponding layer as

\begin{equation}
\label{eq:supp_layer_classification}
\operatorname{layer}(\alpha)=
\begin{cases}
\text{background}, & \alpha\leq\delta_{\mathrm{layer}},\\
\text{foreground}, & \alpha\geq1-\delta_{\mathrm{layer}},\\
\text{mixed}, & \text{otherwise},
\end{cases}
\end{equation}

where $\delta_{\mathrm{layer}}=0.01$. A target pixel contributes to a measurement footprint if its quadrature-derived sampling weight is strictly positive. Mixed source pixels are excluded, and a measurement is discarded entirely if any contributing target pixel is invalid, mixed, or belongs to a different layer from the source pixel. This prevents inconsistent colour constraints across foreground--background boundaries.

\noindent\textbf{Spectral admission.}
We construct an undecimated binomial pyramid with $K=5$ detail bands and one low-frequency residual using the separable binomial kernel $h=\frac{1}{16}[1,4,6,4,1]$. The kernel is progressively dilated at successive pyramid levels, preserving the original spatial resolution at every scale. For each band $l$, we construct the frequency sample set $\mathcal S_l$ using an $8\times8$ grid, yielding $64$ sampled frequencies per band. The frequency-specific admission scores are aggregated using weights proportional to the squared frequency responses of the corresponding pyramid bands, normalised to sum to one.

\noindent\textbf{Numerical optimisation and runtime.}
We solve the source-guided image fitting objective using accelerated projected gradient optimisation~\cite{beck2009fista} with $1024$ iterations. Both the measurement operator and the composition bounds are defined at the original image resolution, independently of the enlarged diffusion sampling window. On a single NVIDIA RTX A6000 GPU, per-image preprocessing takes $42$ seconds and is shared across all edits of the same source image. Each subsequent edit takes approximately $110$ seconds, of which $75$ seconds are spent on diffusion sampling and source-guided reconstruction, as reported in Sec.~4.1 of the main paper. A detailed runtime breakdown is provided in \cref{tab:runtime}.

\subsection{Evaluation Dataset Construction and Edit Protocol}
\label{sec:supp_datasets}

We construct an evaluation set of $360$ facial images from four datasets: a self-collected dataset, the London Face Dataset~\cite{DeBruine2017}, FFHQ~\cite{karras2019style}, and LPFF~\cite{Wu_2023_ICCV}. We randomly select $60$ frontal and $60$ profile images from each of the self-collected and London datasets, $60$ frontal images from FFHQ, and $60$ profile images from LPFF, resulting in a balanced set of $180$ frontal and $180$ profile images. We evaluate twelve anatomical edit types covering different facial regions, deformation directions, and edit magnitudes:

\noindent\textbf{Frontal edits:} cheek reduction, chin narrowing, chin widening, jaw widening, lip fullness, and neck thickening.

\noindent\textbf{Profile edits:} chin advancement, chin reduction, chin downturn, dorsal augmentation, forehead contouring, and nose-tip sharpening.

For each applicable edit type and dataset, we evaluate $10$ cases, yielding a total of $360$ editing cases. All source images are resized to a maximum dimension of $1024$\,px while preserving their aspect ratio. Across the evaluation set, the median of the maximum prescribed displacement per edit is $12.6$\,px, reflecting the fine-grained nature of the geometric modifications. All methods are evaluated on the same source images and prescribed edits.

\subsection{Evaluation Metrics}
\label{sec:supp_metrics}

As paired ground truth is unavailable for fine-grained facial geometry editing, we evaluate the results against the prescribed deformation, the original source image, and the exact geometric warp. We group the evaluation metrics into three categories.

\noindent\textbf{(1) Geometric Accuracy.}
We extract facial contours using SAM~3~\cite{carion2026sam} segmentation boundaries and evaluate the observed contour displacement against the prescribed deformation. Let $g_i$ and $r_i$ denote the prescribed and observed normal displacements, respectively, at contour point $i$, and let $N_c$ denote the number of evaluated contour points. We define the \emph{Displacement Ratio} (DR) as

\begin{equation}
\label{eq:supp_dr}
\mathrm{DR}=
\frac{\sum_{i=1}^{N_c}r_i g_i}
{\sum_{i=1}^{N_c}g_i^2}.
\end{equation}

A value of $1$ indicates that the prescribed displacement is recovered in the least-squares sense, while values below or above $1$ indicate insufficient or excessive displacement, respectively. We additionally measure the \emph{Contour Error} (CE) and \emph{Contour Accuracy} (CA@1px):

\begin{equation}
\label{eq:supp_contour_metrics}
\begin{aligned}
\mathrm{CE}&=\operatorname{median}_i |r_i-g_i|,\\
\mathrm{CA@1px}&=\frac{100}{N_c}
\sum_{i=1}^{N_c}\mathbf{1}[|r_i-g_i|\leq1].
\end{aligned}
\end{equation}

CE measures the median contour deviation from the prescribed target in pixels, while CA@1px measures the percentage of contour points that reach their target positions within one pixel. Lower CE and higher CA@1px indicate more accurate geometric editing.

Following prior work, we additionally report DragBench Mean Distance (MD)~\cite{shi2024dragdiffusion}, which uses DIFT features~\cite{tang2023emergent} to assess whether edited features reach their prescribed target locations; Warp Error (WE)~\cite{zhu2025training}, which measures disagreement with the prescribed geometric warp within the edited region; and optical-flow-based displacement recovery (Flow rec.)~\cite{kroeger2016fast,geng2024motion}, which evaluates how closely the estimated motion between the source and edited images follows the prescribed deformation.

\noindent\textbf{(2) Appearance and Identity Preservation.}
We evaluate unintended appearance and geometric changes outside the editable region using LPIPS$_{\text{out}}$~\cite{zhang2018unreasonable} and optical-flow displacement (Shift), respectively. We dilate the editable region by $9$ pixels before computing these metrics to exclude changes immediately surrounding the intended deformation. Lower values indicate better preservation of the surrounding appearance.

To distinguish identity changes caused by the intended edit from unintended changes elsewhere, we evaluate ArcFace~\cite{deng2019arcface} cosine similarity on two complementary image composites. Let $M$ denote the binary edit mask. We construct

\begin{equation}
\label{eq:supp_identity_composites}
\begin{aligned}
I_{\text{out}}&=M\odot I_s+(1-M)\odot I_o,\\
I_{\text{edit}}&=M\odot I_o+(1-M)\odot I_s.
\end{aligned}
\end{equation}

We compute $\text{ArcFace}_{\text{out}}$ between $I_s$ and $I_{\text{out}}$ to quantify unintended identity changes outside the edited region, and $\text{ArcFace}_{\text{edit}}$ between $I_s$ and $I_{\text{edit}}$ to quantify identity changes attributable to the edit itself. Higher similarity indicates greater identity preservation.

\noindent\textbf{(3) Detail Fidelity.}
We evaluate the preservation of source-specific appearance within the edited region using LPIPS$_{\text{edit}}$ and \emph{Detail}, both computed against the exact geometric warp. While LPIPS$_{\text{edit}}$ measures perceptual disagreement, Detail measures the structural similarity of fine-scale image components. For a grayscale image $I$, we extract its high-frequency component as

\begin{equation}
\label{eq:supp_high_frequency}
H(I)=I-\mathcal G_{\sigma}(I),
\end{equation}

where $\mathcal G_{\sigma}$ denotes Gaussian smoothing with $\sigma=2$\,px at the original image resolution. This high-pass filter has a gain of $0.5$ at approximately $0.09$ cycles/px, emphasising structures finer than approximately $11$\,px, such as skin pores, stubble, and moles.

We compute Detail as the SSIM~\cite{wang2004ssim} between the high-frequency components of the edited image and the exact geometric warp. We use a Gaussian window with $\sigma=1.5$\,px and stability constants $C_1=(0.01L)^2$ and $C_2=(0.03L)^2$, with a fixed dynamic range parameter $L=0.2$. Before filtering, we composite the edited region onto the exact geometric warp to eliminate contributions from unrelated changes outside the region. The resulting SSIM map is averaged over the edit region dilated by $9$\,px.

Lower LPIPS$_{\text{edit}}$ and higher Detail indicate closer agreement with source appearance at the prescribed geometry. Since these metrics quantify source appearance preservation rather than perceptual realism, we complement them with a user study evaluating geometric accuracy and visual realism.

All metrics are aggregated across evaluation cases, and the exact geometric warp is included as an unranked reference.

\subsection{Baseline Methods}
\label{sec:supp_baselines}

We compare OGFlow against 13 image-editing baselines, categorised according to their geometric conditioning and reconstruction mechanisms.

\noindent\textbf{(1) Instruction-based editing.}
FLUX.1 Kontext~\cite{labs2025flux} and Qwen-Image-Edit~\cite{wu2025qwen} perform image editing through natural-language instructions without explicit geometric guidance.

\noindent\textbf{(2) Drag-based editing.}
DragDiffusion~\cite{shi2024dragdiffusion} and FastDrag~\cite{zhao2024fastdrag} guide image editing through sparse source--target point correspondences, while DragFlow~\cite{zhou2026dragflow} uses region-level motion controls.

\noindent\textbf{(3) Field-guided editing.}
Motion Guidance~\cite{geng2024motion} and FreeFine~\cite{zhu2025training} incorporate dense deformation fields to provide explicit geometric guidance during editing.

\noindent\textbf{(4) Warp-based generative refinement.}
We evaluate SDEdit~\cite{meng2022sdedit}, Differential Diffusion~\cite{levin2025differential}, Inpaint4Drag~\cite{lu2025inpaint4drag}, and Magic Fixup~\cite{alzayer2025magic} in a warp-then-refine setting, where an initial geometric transformation establishes the target shape and generative refinement reconstructs the edited appearance.

\noindent\textbf{(5) Inverse-problem solvers.}
FlowChef~\cite{patel2025flowchef} and FlowDPS~\cite{kim2025flowdps} incorporate measurement constraints during flow-matching sampling. We adapt these methods to geometric editing using a point-sampling measurement operator derived from the prescribed deformation, without footprint integration or visibility-aware measurement selection.

All baselines are evaluated on identical source images and intended geometric edits using their respective conditioning interfaces. Detailed input preparation, benchmark-specific adaptations, and inference configurations are provided in \cref{sec:supp_baseline_inputs}.

\subsection{Baseline Conditioning and Evaluation Protocol}
\label{sec:supp_baseline_inputs}

To ensure comparable editing objectives, we derive the conditioning inputs of each baseline from the same prescribed geometric deformation used by our method. The dense forward displacement field $\mathbf{f}$ is converted into the representation supported by each baseline. Although these representations differ in the precision of geometric information they convey, all methods receive identical source images and intended edits. We use fixed method-specific configurations without per-case or per-edit parameter tuning, generating one output per case with seed $0$ where supported. Unless otherwise specified, we use the prompt ``a photograph of a person''.

\noindent\textbf{Shared evaluation protocol.}
For baseline conditioning, we identify the moving region as facial pixels with displacement magnitude $\|\mathbf{f}\|>0.5$\,px. Methods operating at a fixed resolution receive a square window enclosing the moving region with a $48$\,px margin, resized to their native resolution using Lanczos interpolation \cite{turkowski1990filters}. For methods requiring an initial geometric warp, we resample the moving region using the dense backward displacement field and composite it over the unchanged source image. The region vacated by the deformation defines the inpainting mask. For crop-based methods, we resize the edited output back to the original resolution and composite it into the source image using a $24$\,px feathered band around the source and target regions. This post-processing limits unintended changes outside the edited region, favouring appearance preservation for these baselines.

\noindent\textbf{Instruction-based editing.}
FLUX.1 Kontext~\cite{labs2025flux} and Qwen-Image-Edit~\cite{wu2025qwen} receive a fixed text instruction for each edit type, together with a common suffix requesting preservation of the remaining facial appearance. Neither method receives explicit geometric guidance or an edit mask. These comparisons evaluate the extent to which instruction-based editors can reproduce the intended geometric modification without explicit displacement information.

\noindent\textbf{Drag-based editing.}
All drag-based methods operate on a square window enclosing the moving region with a $48$\,px margin, resized to $512\times512$ using Lanczos interpolation~\cite{turkowski1990filters}. We use the background prompt ``a photograph of a person'' and an empty edit prompt. DragDiffusion~\cite{shi2024dragdiffusion} and FastDrag~\cite{zhao2024fastdrag} receive sparse source--target point correspondences derived from the forward displacement field $F$. For each connected moving region, we define its core as the pixels with displacement magnitudes of at least $50\%$ of the regional maximum. We select up to five control points within this core, starting with the point of maximum displacement and selecting the remaining points through farthest-point sampling. Each target position is obtained by applying the prescribed forward displacement to its corresponding control point. The editable mask is defined as the union of the source and target regions, dilated by $24$\,px. For DragFlow~\cite{zhou2026dragflow}, each connected moving region is represented by a least-squares rigid transformation fitted to its core pixels, excluding components smaller than $5\%$ of the total moving area. Rotation is included only when it reduces the root-mean-square fitting error by at least $25\%$. These representations approximate the prescribed dense deformation within the respective conditioning interfaces of the baselines. For all drag-based methods, we resample the edited output to the original image resolution and composite it within the union of the source and target regions, dilated by $24$\,px, using Gaussian feathering with $\sigma=6$\,px to ensure smooth boundary transitions.

\noindent\textbf{Field-guided editing.}
FreeFine~\cite{zhu2025training} receives our dense backward warp in place of its original affine transformation, providing more precise geometric conditioning. Hair, neck, and clothing are included in its preservation mask, subject to the intended edit. Motion Guidance~\cite{geng2024motion} receives the dense forward displacement field restricted to the editable region and rescaled to its $512$\,px operating resolution, together with the corresponding editable latent mask and an empty text prompt.

\noindent\textbf{Warp-based generative refinement.}
Inpaint4Drag~\cite{lu2025inpaint4drag} receives the moving-region mask and up to $100$ source--target point correspondences per connected region, sampled from the prescribed displacement field. We retain its released bidirectional warping and inpainting procedure. For Warp + SDEdit~\cite{meng2022sdedit}, we complete the vacated region using Telea inpainting \cite{telea2004image} and perform image-to-image refinement with a fixed sampling strength of $0.5$. Warp + Differential Diffusion~\cite{levin2025differential} receives a spatial strength map with values of $0.5$ within the edit band, $1.0$ within the vacated region, and $0$ elsewhere. Magic Fixup~\cite{alzayer2025magic} receives the coarse warped image with zero alpha in the vacated region, together with the original image window as a reference. These comparisons evaluate whether conventional generative refinement can preserve source appearance after the prescribed geometric transformation.

\noindent\textbf{Inverse-problem solvers.}
For FlowDPS~\cite{kim2025flowdps} and FlowChef~\cite{patel2025flowchef}, we formulate the geometric edit as an inverse problem using point-based source measurements derived from the prescribed deformation. The unknown $x$ represents the edited image window, with measurement constraints

\begin{equation}
\label{eq:supp_baseline_measurements}
\begin{aligned}
x(\mathbf{p}+\mathbf{f}(\mathbf{p})) &= I_s(\mathbf{p}),\\
x(\mathbf{q}) &= I_s(\mathbf{q}),
\end{aligned}
\end{equation}

where $\mathbf{p}$ and $\mathbf{q}$ denote moving and stationary source-pixel locations, respectively, and off-grid target colours are evaluated through interpolation. Newly exposed background regions remain unmeasured. We follow the released solver configurations using $28$ sampling steps, a classifier-free guidance scale of $2.0$, and a guidance step size of $15$. The median measurement residuals are $2.6$ and $2.7$ intensity levels for FlowDPS and FlowChef, respectively. Unlike our full measurement model, these constraints do not account for deformed pixel footprints or visibility-aware measurement selection. We separately investigate the effects of these components in \cref{sec:supp_ablation_measurements}.

\alledits

\section{Additional Ablation Studies}
\label{sec:supp_ablations}

\subsection{Visibility-Aware Measurements}
\label{sec:supp_ablation_measurements}

We investigate the individual and combined effects of footprint-based sampling and visibility-aware measurement selection on the London Face Dataset \cite{DeBruine2017} evaluation set. All variants use the same deformation fields, generative backbone, and reconstruction pipeline, differing only in the construction of the measurement operator $A$. The quantitative results are presented in \cref{tab:measurement_ablation}.

\noindent\textbf{Point sampling.}
We replace the deformed pixel footprints with bilinear point sampling and disable visibility-aware measurement selection. Each source pixel $p$ constrains the interpolated target colour at its mapped position $\phi(p)$:

\begin{equation}
\label{eq:supp_point_measurement}
(Ax)_p=\sum_q x(q)\Lambda(\phi(p)-q).
\end{equation}

This formulation ignores local stretching, compression, and shearing of the source-pixel area, making the measurement weights dependent on the subpixel position of $\phi(p)$ relative to the target grid. Furthermore, without visibility selection, measurements can include contributions from different surfaces. Consequently, contour error increases to $1.546$\,px and high-frequency similarity decreases to $0.9313$, demonstrating the limitations of point-based measurements without surface-ownership constraints.

\noindent\textbf{Point sampling with visibility.}
We retain point sampling but introduce our visibility-aware measurement selection, discarding measurements whose contributing target pixels are invalid or belong to a different visible layer. This isolates the effect of visibility selection independently of footprint integration. Contour error decreases from $1.546$ to $0.664$\,px, while LPIPS$_{\text{edit}}$ decreases from $0.0537$ to $0.0054$. These improvements demonstrate that excluding inconsistent measurements is essential for preserving both the prescribed geometry and source appearance. However, point sampling still fails to account for the spatial extent of deformed source pixels.

\noindent\textbf{Footprints without visibility.}
We restore footprint-based measurements by integrating over the locally deformed source-pixel area using $4\times4$ quadrature samples, but disable visibility and surface-ownership filtering. Although this formulation accounts for local changes in pixel area, it can introduce incorrect colour constraints when footprints cross foreground--background boundaries or overlap occluded surfaces. Contour error increases to $1.750$\,px and high-frequency similarity decreases to $0.9253$. These results show that footprint integration alone is insufficient and can be detrimental when measurements do not respect surface visibility.

\noindent\textbf{Footprints with visibility (full method).}
Our full measurement model combines deformation-aware footprint integration with visibility-aware measurement selection. By retaining only geometrically valid measurements whose footprints belong to the corresponding visible surface, we account for local deformation without introducing inconsistent colour constraints. Compared with visibility-aware point sampling, the full method reduces contour error from $0.664$ to $0.558$\,px and increases contour accuracy from $68.3\%$ to $72.9\%$, while improving both detail fidelity metrics. These results demonstrate the complementary roles of the two components: visibility selection determines which source measurements remain reliable, while footprint integration determines how these measurements constrain the edited image.

\measurementablation

\subsection{Spectral Admission and Spatial Freedom}
\label{sec:supp_ablation_admission}

We investigate the importance of deriving spectral admission from the measurement operator, together with the spatial and frequency selectivity of the resulting admission maps. All variants are evaluated on the London Face Dataset \cite{DeBruine2017} evaluation set, with quantitative results reported in \cref{tab:admission_ablation}.

\noindent\textbf{Geometry-only admission.}
We replace the operator-derived admission criterion with a geometry-based Nyquist heuristic computed from the local deformation Jacobian and sampling coverage. A frequency band is admitted where its wavelength falls below twice the estimated local source sampling distance. Unlike our formulation, this heuristic does not account for the frequency response of individual footprints, visibility-aware measurement selection, or measurement uncertainty. Although geometric accuracy remains comparable, LPIPS$_{\text{edit}}$ increases from $0.0030$ to $0.0061$, and Detail decreases from $0.9774$ to $0.9736$. These results demonstrate that local deformation alone does not fully characterise the information retained by the source measurements, motivating admission derived directly from the measurement operator.

\noindent\textbf{Admit everything in support.}
We set all spectral admission maps and the spatial generation freedom map to one within the editable foreground support, while retaining the layer constraints and final source-guided fitting. This allows the generative model to re-synthesise the entire editable facial region without distinguishing between strongly and weakly constrained details. Compared with the full method, LPIPS$_{\text{edit}}$ increases to $0.0039$ and Detail decreases to $0.9681$. This indicates that unrestricted generation can unnecessarily replace source-supported appearance, even when the final reconstruction is constrained by the source measurements.

\noindent\textbf{No spectral admission.}
We remove frequency selectivity while retaining spatially varying admission by replacing each band-specific map with the maximum admission across all bands:

\begin{equation}
\label{eq:supp_no_spectral}
a_l'(q)=\max_{0\leq j\leq K}a_j(q).
\end{equation}

Consequently, whenever a frequency band is weakly constrained, generation is equally admitted across all spatial scales at that location, including those where the source still provides reliable information. This reduces contour accuracy from $72.9\%$ to $70.2\%$ and increases LPIPS$_{\text{edit}}$ from $0.0030$ to $0.0035$. These results support the use of frequency-dependent admission to preserve reliable source information while selectively incorporating generated details.

\noindent\textbf{No spatial freedom.}
We remove spatial variation while retaining frequency selectivity by replacing each spectral admission map with its mean over the editable foreground support. The spatial generation freedom map is subsequently recomputed from these spatially uniform band weights. As a result, admission within each frequency band no longer adapts to local differences in deformation and measurement support. LPIPS$_{\text{edit}}$ increases from $0.0030$ to $0.0040$, while contour accuracy decreases from $72.9\%$ to $71.0\%$. This demonstrates the benefit of spatially adaptive admission, particularly when different regions retain different amounts of source information.

\noindent\textbf{Full-band reconstruction.}
We retain the operator-derived admission maps and measurement-guided diffusion sampling but disable frequency-selective composition. Instead of combining warped and generated details across individual frequency bands, we directly use the generated image $I_g$ as the input to the final source-guided fitting. Unlike unrestricted generation, this variant retains spatially selective diffusion sampling and isolates the contribution of band-wise composition. Contour error increases from $0.558$ to $0.603$\,px, while Detail decreases from $0.9774$ to $0.9678$. These results indicate that spatially selective generation alone does not fully preserve source-supported details, motivating their explicit recovery through frequency-selective composition. Overall, the full method achieves the best performance across all four metrics. These ablations demonstrate the complementary roles of operator-derived admission, spatially and spectrally selective generation, and frequency-selective composition in preserving source appearance under the prescribed deformation.

\admissionablation

\subsection{Generative Backbone Compatibility}
\label{sec:supp_ablation_backbones}

We evaluate the compatibility of our framework with different pretrained generative models on the London Face Dataset~\cite{DeBruine2017} by replacing FLUX.1 Kontext with Qwen-Image-Edit~\cite{wu2025qwen} and Stable Diffusion 3~\cite{esser2024scaling}, without additional training. As shown in \cref{tab:backbone_ablation}, all three backbones achieve comparable edit accuracy and detail fidelity. FLUX.1 Kontext achieves the best geometric accuracy, while both alternative backbones achieve slightly better detail fidelity. These results demonstrate that our framework is not restricted to a specific generative backbone and maintains precise geometric control through explicit deformation and source-measurement constraints.

\backboneablation

\nonfacialresults

\section{Additional Qualitative Results}
\label{sec:supp_qualitative}

\subsection{Qualitative Results Across Anatomical Edits}
\label{sec:supp_edit_types}

In \cref{fig:alledits}, we demonstrate the applicability of our method across all twelve anatomical edit types, comprising six frontal and six profile edits on the same subject. These edits encompass both local modifications, such as lip fullness and nose tip sharpening, and broader geometric changes, such as jaw widening, neck thickening, and chin advancement. Across these diverse edits, our method closely follows the prescribed target contours while preserving source-specific skin texture, facial hair, and surrounding appearance. These results demonstrate the ability of our framework to accommodate different anatomical regions, deformation directions, and edit magnitudes without requiring edit-specific model training.

\subsection{Qualitative Results Across Datasets}
\label{sec:supp_dataset_examples}

\datasetqualone
\datasetqualtwo
\datasetqualthree

We provide additional qualitative comparisons on the self-collected, London Face \cite{DeBruine2017}, FFHQ \cite{karras2019style}, and LPFF \cite{Wu_2023_ICCV} datasets in Fig.~\ref{fig:datasetqualone}, Fig.~\ref{fig:datasetqualtwo}, and Fig.~\ref{fig:datasetqualthree}. To further evaluate robustness, we present challenging examples with larger edit magnitudes, involving substantial local stretching, compression, and changes in facial contours. Such deformations amplify the limitations of conventional warping and generative editing, particularly in regions containing fine skin texture and facial hair. Across these examples, our method closely follows the prescribed target contours while better preserving source-specific details and surrounding appearance, demonstrating its applicability beyond subtle geometric modifications.

\nativeeditingmethodone
\nativeeditingmethodtwo

\subsection{Comparison with Face-Specific Editing Methods}
\label{sec:supp_face_specific}

Although Envisage~\cite{agarwal2026envisage} is the closest related work in facial geometry editing, we select LandmarkDiff~\cite{landmarkdiff2026} for direct comparison, as its explicit landmark-based controls enable a controlled evaluation under identical geometric edit specifications. To ensure comparable editing objectives, we adopt LandmarkDiff's native landmark displacements as control points for our TPS deformation rather than using our anatomical presets. We evaluate three rhinoplasty edits---alar narrowing, tip rotation, and full rhinoplasty---using both the ControlNet and img2img variants of LandmarkDiff.

As shown in \cref{fig:nativeeditingmethodone,fig:nativeeditingmethodtwo}, LandmarkDiff (ControlNet) introduces noticeable changes in skin colour, nasal appearance, and surrounding facial regions, while its img2img variant better preserves the original appearance but over-smooths fine skin texture and facial hair. In contrast, our method follows the prescribed landmark displacements while retaining source-specific texture, shading, and surrounding facial appearance. These results also demonstrate that our framework can accommodate externally specified geometric controls without relying on our anatomical presets or requiring additional training.

\subsection{Qualitative Comparison with Baselines}
\label{sec:supp_all_baselines}

In \cref{fig:allbaselines}, we provide an extended qualitative comparison on a representative chin widening example from our self-collected dataset. All methods receive the same intended geometric edit through their respective conditioning interfaces. This example is particularly challenging because enlarging the chin requires preserving and reconstructing fine facial hair along the deformed contour.

FlowChef and FlowDPS introduce substantial texture smoothing, while Warp + SDEdit suppresses fine facial hair and Warp + Differential Diffusion alters the original hair pattern. Inpaint4Drag introduces visible boundary artefacts, whereas Motion Guidance generates unintended content near the mouth. Several drag-based methods also exhibit deviations from the prescribed target contour. In contrast, our method closely follows the intended geometry while retaining source-specific beard texture, skin appearance, and surrounding facial details. These comparisons illustrate the importance of jointly controlling geometric accuracy and source-supported detail during reconstruction.

\allbaselines

\subsection{Generalisation Beyond Facial Images}
\label{sec:supp_generalisation}

Although our framework is developed for fine-grained facial geometry editing, its core reconstruction procedure depends only on a prescribed deformation field and an editable region, rather than on facial anatomy itself. To illustrate this broader applicability, we evaluate our method on non-facial examples from the Motion Guidance~\cite{geng2024motion} example set. Following their setup, we use the same dense target flow as the geometric edit specification and compare directly against Motion Guidance under the same input deformation. As shown in \cref{fig:nonfacialresults}, our method better preserves source-supported appearance while synthesising plausible details in weakly constrained regions. These examples suggest that the observation-guided reconstruction framework generalises beyond facial editing when a suitable dense flow is available.

\userstudyfigure

\section{User Study Details}
\label{sec:supp_user_study}

\subsection{Setup} A total of $31$ unpaid volunteers participated in the study anonymously. The study covers five edit types (cheek reduction, jaw widening, chin advancement, chin reduction, and chin widening), with three identities per edit: $5$ from FFHQ and LPFF, $4$ from the London Face Dataset, and $6$ from our self-collected dataset. For each identity, we compare our method against each of the four baselines, yielding $60$ comparison pairs. Each participant evaluated $25$ pairs, with five per edit type and six or seven per baseline, resulting in $775$ judgements per question. The presentation order and left--right placement of the competing results were randomised independently for each participant.

\subsection{Interface} \cref{fig:user_study_interface} shows one page. Each trial shows the original photo and the two results in random order, together with close-ups of the edited region and the target contour in red. The target contour is the same for both results, and the close-ups are cropped around it, so neither depends on the method. On a desktop, participants could also magnify the close-ups, flicker between result and original, and hold a key to show the original. The two questions read: ``In which of the two results is the \{cheek, jaw, chin\} outline closer to the red target line?'' and ``Which of the two results looks more realistic: still clearly the same person, with natural skin texture and no visible artefacts?''.

\subsection{Analysis} We report the share of trials in which participants chose our result. The overall $95\%$ confidence intervals are $[73.9, 83.1]$ for edit accuracy and $[73.0, 81.9]$ for realism. Since each participant made many comparisons, the confidence intervals are bootstrapped over participants, and significance is tested per participant with a permutation test, corrected for the $8$ comparisons (Holm). On each question, $29$ of the $31$ participants preferred our result on most of their comparisons, and excluding the four sessions shorter than five minutes leaves the overall win rates at $78.7\%$ and $77.6\%$. The two answers are correlated, as participants chose the same result for both questions on $84\%$ of the pages. Since participants had to pick one result, pairs where both results match the target equally well pull the win rates towards $50\%$.

\failurecases

\section{Limitations and Failure Cases}
\label{sec:supp_limitations}

\subsection{Representative Failure Cases}
\label{sec:supp_failure_cases}

We present representative failure cases in \cref{fig:failurecases}, highlighting the limitations of background completion and the sensitivity of our framework to inaccurate geometric and visibility estimates.

\noindent\textbf{Large object displacements.}
We consider two examples from the Motion Guidance~\cite{geng2024motion} example set, involving translations of an apple and a lion by $150$ and $100$ pixels, respectively. Although our method follows the prescribed displacement, the large regions exposed by these translations require substantial background completion. Our current approach relies on classical Telea inpainting \cite{telea2004image}, which cannot reliably reconstruct complex background structures, resulting in visible smoothing and boundary artefacts. Furthermore, inaccurate motion support, as illustrated by the rectangular support in the lion example, introduces discontinuities along the displaced region.

\noindent\textbf{Occlusions and inaccurate facial contours.}
Our framework relies on accurate facial correspondences and foreground segmentation to construct the deformation and measurement operator. In the cheek reduction example, overlapping hair and an earring interfere with the estimation of the facial contour. Consequently, the prescribed deformation unintentionally displaces these structures, introducing distortions around the earring and hair strands. Since the subsequent reconstruction follows the prescribed geometry, it cannot reliably correct errors introduced during deformation estimation.

\subsection{Method Limitations}
\label{sec:supp_method_limitations}

\noindent\textbf{Dependence on geometric and visibility estimates.}
Our method assumes that the prescribed deformation and layered scene representation accurately describe the intended edit. Errors in dense facial correspondences, foreground segmentation, or surface ownership can propagate to the measurement operator and subsequent reconstruction. More accurate correspondence and occlusion reasoning could improve robustness in challenging cases.

\noindent\textbf{Background completion.}
We use classical inpainting to complete previously occluded background regions and keep the resulting background fixed during reconstruction. While sufficient for small facial contour changes, this approach is less suitable for large displacements that reveal complex textures or structures. Incorporating a generative background completion mechanism could address this limitation.

\noindent\textbf{Large deformations and illumination changes.}
Our formulation primarily targets fine-grained geometric edits, for which the original source colours provide meaningful appearance constraints. Large deformations can introduce previously unseen surfaces or require changes in shading and illumination that cannot be recovered from the source image alone. Extending our observation model with explicit 3D geometry and illumination reasoning could enable more substantial edits while maintaining source consistency.

\end{document}